%% file: iclr2027_conference.tex
\documentclass{article} 
\usepackage[preprint]{iclr2027_conference}
\usepackage{times}

\usepackage{hyperref}
\usepackage{url}
\input{math_commands.tex}

\definecolor{pastelblue}{RGB}{43,115,187}
\definecolor{pastelgreen}{RGB}{63,159,95}

\definecolor{oxfordblue}{HTML}{163A70}
\definecolor{softbluebg}{HTML}{EAF3FF}
\definecolor{deepviolet}{HTML}{4B2E83}
\definecolor{coolgraybg}{HTML}{F3F4F7}

\hypersetup{
  colorlinks=true,
  citecolor=pastelgreen,
  linkcolor=pastelblue,    
  urlcolor=pastelblue      
}

\newcommand{\AlgNameShort}{\textsc{\small{CCFO}}\xspace}
\newcommand{\AlgNameDef}{\textbf{C}hance-\textbf{C}onstrained \textbf{F}low \textbf{O}ptimization (\textsc{\small{CCFO}})\xspace}

\newcommand{\AlgNameACGM}{\textsc{\small{Augmented CGM-relax}}\xspace}
\newcommand{\AlgNameCFO}{\textsc{\small{CFO}}\xspace}
\newcommand{\AlgNameRewardFT}{\textsc{\small{Reward FT}}\xspace}

\title{Chance-Constrained Flow Optimization}

\author{%
\begin{minipage}{\dimexpr\textwidth-2\tabcolsep\relax}
\raggedright
{\bfseries
Zifan Wang$^{1}$ \quad Riccardo De Santi$^{2,3}$ \quad Michael M.~Zavlanos$^{4}$\\[0.15em]
Andreas Krause$^{2,3}$ \quad Karl H.~Johansson$^{1}$
}\\[0.6em]
{\normalfont\normalsize
$^{1}$KTH Royal Institute of Technology \quad $^{2}$ETH Zurich\\
$^{3}$ETH AI Center \quad $^{4}$Duke University
}
\end{minipage}%
}

\renewcommand{\eqref}[1]{\textup{(\ref{#1})}}
\begin{document}

\maketitle

\begin{abstract}
Adapting pre-trained diffusion and flow models to optimize downstream utilities is central to their real-world deployment. Existing steering methods typically optimize average rewards or impose constraints on average properties. However, downstream requirements often concern the probability of generating samples that meet particular criteria, which cannot be represented by average rewards or constraints. To address this gap, we propose \AlgNameDef, a distributional steering framework that maximizes expected reward while explicitly controlling the probability of constraint satisfaction. For such a constrained optimization problem, we theoretically derive a closed-form expression for the optimal dual variable, which allows to directly characterize the optimal distribution. This characterization decomposes \AlgNameShort into a scalable two-stage procedure: a lightweight dual variable estimation and a single entropy-regularized fine-tuning step via a specific pseudo-reward. By decoupling dual estimation from model fine-tuning, \AlgNameShort achieves a computational cost comparable to that of standard expected-reward fine-tuning methods. Experiments on 2D illustrative examples, high-dimensional text-to-image generation, and protein sequence design establish that \AlgNameShort achieves better reward–feasibility trade-offs than state-of-the-art baseline methods.
\end{abstract}


\input{1_intro}
\input{2_prelim}

\input{3_method}

\input{5_theory}

\input{6_experiment}

\input{7_conclusion}

\subsection*{AI use statement}



In this work, we used generative AI tools for implementing methods.
We have not used generative AI tools for helping develop theoretical models or conceptual frameworks, formulating mathematical claims, providing critical ingredients for proving mathematical claims, assisting in the writing of proofs, designing or providing feedback on research  methodology or experiments, and interpreting results, and 
generating synthetic data sets, proposing or refining hypotheses, assisting with translation, cleaning and reformat dataset, supporting qualitative and thematic data analysis are not applicable to this work.
Additionally, we used generative AI tools for 
creating or editing code and editing a research paper to improve readability. We verified the LLM-generated code. We take responsibility for the final content of this work, including text, claims or artifacts produced with the aid of generative AI.





\subsection*{Reproducibility statement}



We have made the following efforts to ensure that our results can be reproduced.
All theoretical claims are stated with their assumptions in the main paper, and their detailed proofs can be found in Appendix~\ref{app:proof} and \ref{sec:ccfo-gated}. Appendix~\ref{sec:experimental_details} provides the experimental details for all the experiments, including the 2D example, text-to-image generation, and protein sequence design. For each experiment, we provide detailed information required to reproduce the results, including the employed dataset, reward model, pre-trained model, fine-tuning method, evaluation metrics, and hyperparameters.



\bibliography{iclr2027_conference}
\bibliographystyle{iclr2027_conference}

\appendix
\include{Appendix}

\end{document}

%% file: math_commands.tex
\usepackage{amsmath,amsfonts,bm}
\usepackage{amsthm}

\usepackage{float}

\newtheorem{lemma}{Lemma}
\newtheorem{theorem}{Theorem}

\newtheorem{proposition}{Proposition}

\usepackage{subfigure}
\usepackage{pgfplots}

\usepackage{multirow}
\usepackage{algorithmic}
\usepackage[ruled,vlined]{algorithm2e}       
\usepackage{wrapfig}
\usepackage{booktabs}

\usepackage{cleveref}

\def\eqref#1{equation~\ref{#1}}

\def\1{\bm{1}}

\DeclareMathAlphabet{\mathsfit}{\encodingdefault}{\sfdefault}{m}{sl}
\SetMathAlphabet{\mathsfit}{bold}{\encodingdefault}{\sfdefault}{bx}{n}

\newcommand{\E}{\mathbb{E}}



%% file: 1_intro.tex
\section{Introduction}

\looseness -1 Diffusion and flow models have become powerful tools for learning complex data distributions and generating high-quality samples \citep{lipman2022flow,liu2022flow,ho2020denoising,song2019generative,song2020score}.
They have been widely adopted across domains such as vision \citep{song2020score}, biology \citep{chi2025diffusion}, and chemistry \citep{corso2022diffdock,hoogeboom2022equivariant}. 
In many downstream applications, however, their practical value depends not only on reproducing the training distribution, but also on whether they can be steered toward the task-specific goals. A common approach is to fine-tune the model by maximizing the expected reward of generated samples while penalizing deviations from the pre-trained distribution through a Kullback–Leibler (KL) divergence. This KL-regularized formulation provides a principled foundation for reward-guided adaptation and underlies a range of fine-tuning methods for diffusion and flow models \citep{domingo2024adjoint,liu2026flow,zheng2025diffusionnft,choi2026scaling}.
Extending this line, recent works \citep{khalafi2026composition,gutjahr2025constrained,smith2025calibrating} also incorporates expected-reward constraints on the generated distribution.


These expected objectives and constraints primarily focus on the average performance of the generated distribution.
Many downstream requirements, however, concern the probability of generating samples that meet a prescribed criterion.
For example, in protein design, sequence novelty can be quantified by the mutation distance from a reference sequence \citep{yang2026steering}, motivating requirements that a prescribed fraction of generated sequences exceed a desired novelty threshold.
Such a requirement concerns how frequently the novelty criterion is satisfied, rather than the average mutation distance.
More generally, a favorable average property value can coexist with a substantial probability of violating a desired threshold, since high scores on some samples can compensate for low scores on others.
Consequently, optimizing expected rewards or constraining expected property values alone does not, in general, guarantee a prescribed probability of constraint satisfaction.


\looseness -1 To address this limitation, we consider the distributional steering problem that maximizes expected reward under KL regularization while imposing a lower bound on the probability of constraint satisfaction. 
This chance-constrained formulation directly controls the allowable probability of constraint violation of the generated distribution, and enables utility optimization subject to an explicit probabilistic feasibility requirement.
We propose \AlgNameDef, an efficient method to steer generative models under chance constraints. 
Our key theoretical result shows that the resulting distributional optimization problem admits an exact reduction to a one-dimensional convex optimization over a nonnegative dual multiplier.
Moreover, the optimal multiplier has a closed-form expression that depends only on expectations under the pre-trained distribution and can therefore be estimated efficiently from pre-trained samples.
Given this multiplier, the optimal primal distribution takes a Boltzmann form and coincides with the solution of a standard KL-regularized fine-tuning problem under a modified pseudo-reward.
As a result, once a single scalar multiplier is estimated, the original chance-constrained problem can be solved with one call to an off-the-shelf entropy-regularized fine-tuning method.
\AlgNameShort therefore combines explicit control of probabilistic feasibility with the computational simplicity of standard reward-guided adaptation.

Our main contribution are threefold:
\begin{itemize}
    \item \textbf{Chance constrained distributional formulation and optimal characterization.} We formulate KL-regularized reward maximization under a prescribed minimum probability of constraint satisfaction. We characterize the optimal distribution and derive a closed-form expression for the optimal dual multiplier.
    \item \textbf{Efficient fine-tuning and sensitivity analysis.} We translate this characterization into a two-stage algorithm consisting of pre-trained-sample-based dual estimation and a single fine-tuning run. We further quantify how multiplier estimation errors and imperfect constraint evaluations perturb the induced target distribution.
    \item \textbf{Empirical evaluation across generative domains.} We evaluate \AlgNameShort on 2D illustrative examples, high-dimensional text-to-image generation, and protein sequence design. Across these settings, \AlgNameShort achieves improved reward--feasibility trade-offs compared with baseline methods.
\end{itemize}

%% file: 2_prelim.tex
\section{Background}

\subsection{Generative Flow and Diffusion Models}

\looseness -1 Flow-based generative models aim to approximately sample data points from a data distribution $p_{\text{data}}$ \citep{lipman2024flow}. A convenient perspective is to construct a continuous-time transport that maps samples from a simple source distribution $p_0$ (e.g., a standard Gaussian) into samples from $p_{\text{data}}$.

\looseness -1 A generative flow is characterized as a time-dependent map $\psi : [0,1]\times \mathbb{R}^d \to \mathbb{R}^d, \; (t,x)\mapsto \psi_t(x),$
which transports an initial random variable $X_0\sim p_0$ along the trajectory $X_t = \psi_t(X_0), \; t\in[0,1]$, 
so that ideally $X_1 \sim p_{\mathrm{data}}$. A common parametrization defines $\psi_t$ through a time-dependent velocity field $u : [0,1]\times \mathbb{R}^d \to \mathbb{R}^d,$
via the flow ODE 
$\frac{d}{dt}\psi_t(x)=u_t(\psi_t(x)), \qquad \psi_0(x)=x.$
If $X_0\sim p_0$ and $X_t=\psi_t(X_0)$, then the model induces a path of marginal distributions $\{p_t\}_{t\in[0,1]}$, with terminal distribution $p_1$. The pair $(u, \{p_t\}_{t\in[0,1]})$ is consistent with the flow dynamics if the induced density path satisfies the continuity equation $\partial_t p_t(x) + \nabla \cdot \big(p_t(x)\,u_t(x)\big) = 0,$
which expresses conservation of probability mass under the deterministic transport. We write $p^u := \{p_t^u\}_{t\in[0,1]}$ for the marginal density path induced by a velocity field $u$. 

\looseness -1 Standard flow-matching methods learn a parameterized velocity field $u^\pi$ whose induced terminal distribution $p_1^{u^\pi}$ approximates $p_{\mathrm{data}}$.
After training, sampling proceeds by drawing $X_0\sim p_0$ and numerically integrating the ODE to obtain $X_1 \sim p_1^{u^\pi}$.
Diffusion models admit an equivalent ODE formulation with the same marginal densities, so the notation and results of this paper apply to both flow and diffusion models \citep{lipman2024flow}.

\subsection{Entropy-Regularized Fine-Tuning}

\looseness -1 Consider a generative flow model be parameterized by $\pi$. We denote its induced sampling distribution $p_1^{u^\pi}$ by $p^{\pi}$ for simplicity of notation.
Assume that the model is pre-trained, and can generate samples from the distribution $p^{\mathrm{pre}}$.
Given a reward function $r:\mathcal{X}\to\mathbb{R}$ that scores samples, the goal of fine-tuning is to learn a new sampling distribution that increases the reward while remaining close to the pre-trained sampling distribution $p^{\mathrm{pre}}$.
The standard KL-regularized fine-tuning problem is
\begin{equation}
\max_{p_\pi\in\mathcal{P}(\mathcal{X})}
\; \mathbb{E}_{X\sim p_\pi}[r(X)]
- \alpha D_{\mathrm{KL}}(p^\pi\|p^{\mathrm{pre}}).
\label{eq:standard-ft}
\end{equation}
which optimizes the expectation of the reward distribution, penalized by a KL divergence term multiplied by $\alpha$. The optimal distribution of \eqref{eq:standard-ft} admits the closed-form Boltzmann distribution $p^\star(x)
\;\propto\;
p^{\mathrm{pre}}(x)\,\exp\!\left(r(x)/\alpha\right).$
This can be solved by stochastic optimal control methods \citep{domingo2024adjoint,uehara2024fine} and reinforcement learning methods \citep{zheng2025diffusionnft,liu2026flow,choi2026scaling,bergmeister2026reinforce}.

%% file: 3_method.tex
\section{Chance Constrained Flow Optimization}

\subsection{Problem Formulation}

\looseness -1  Starting from a pre-trained model with terminal distribution $p^{\mathrm{pre}}$, we seek a fine-tuned distribution $p^\pi$ that maximizes reward while ensuring that the generated sample is feasible with probability at least $1-\beta$. We consider the following generative optimization problem
\begin{align}
    \label{eq:primal_cc}
    & \max_{p^\pi} \E_{p^\pi}[r(X)]  - \alpha D_{\mathrm{KL}}(p^\pi || p^{\text{pre}}), \qquad {\rm{s.t.}} \quad  \mathbb{P}\left[g(X)\leq 0, X \sim p^\pi \right]\geq 1- \beta 
\end{align}
Using the indicator $s(x)=\mathbf{1}\{g(x)\le 0\}$, we may equivalently rewrite \eqref{eq:primal_cc} as
\begin{equation}
\max_{p^\pi}
\; \mathbb{E}_{X\sim p^\pi}[r(X)]
- \alpha D_{\mathrm{KL}}(p^\pi\|p^{\mathrm{pre}})
\qquad
{\rm{s.t.}}
\quad
\mathbb{E}_{X\sim p^\pi}[s(X)]\ge 1-\beta.
\label{eq:ccgo-indicator}
\end{equation}
\looseness -1 
The constraint is thus an expectation of a binary indicator function. Unlike a constraint on an average property value, it directly lower-bounds the probability mass assigned to the feasible set. As we show next, this binary structure is what makes the problem tractable in closed form.


\subsection{Reformulation}
\looseness -1 
Since the constraint in \eqref{eq:ccgo-indicator} is affine in the optimizing distribution, we introduce a Lagrange multiplier $\lambda\ge 0$ and write the Lagrangian
\[
\mathcal{L}(p,\lambda)
=
\mathbb{E}_{p}[r(X)+\lambda s(X)]
-\alpha D_{\mathrm{KL}}(p\|p^{\mathrm{pre}})
-\lambda(1-\beta).
\]
For any fixed $\lambda\ge 0$, maximizing $\mathcal{L}(p,\lambda)$ over $p$ is a standard KL-regularized fine-tuning problem with modified reward $r(x)+\lambda s(x)$. The following result shows that the resulting dual problem is a one-dimensional convex program whose solution is available in closed form.

\begin{theorem}
\label{thm:chance_reformulation}
Let $\alpha>0$, $\beta\in(0,1)$, and $\E_{p^{\mathrm{pre}}}\!\left[e^{r(X)/\alpha}\right]<\infty$. 
Define  $A:=\E_{p^{\mathrm{pre}}}\!\left[e^{r(X)/\alpha}\mathbf 1\{g(X)>0\}\right]$ and $B:=\E_{p^{\mathrm{pre}}}\!\left[e^{r(X)/\alpha}\mathbf 1\{g(X)\le 0\}\right]>0$.
Then, the problem \eqref{eq:primal_cc} is equivalent to 
\begin{align}
    \label{eq:G_lambda}
    \min_{\lambda \geq 0} G(\lambda)
    :=
    \alpha\log
    \E_{p^{\mathrm{pre}}}\!\left[
    \exp\!\left(\frac{r(X)+\lambda s(X)}{\alpha}\right)
    \right]
    -\lambda(1-\beta),
\end{align}
whose optimal solution is $\lambda^* = \alpha\left[\log\frac{(1-\beta)A}{\beta B}\right]_+$, where $[u]_+:=\max\{u,0\}$.
The optimal distribution of \eqref{eq:primal_cc} satisfies $p^*(x) \propto p^{\mathrm{pre}}(x) \exp\left(\frac{r(x)+\lambda^* s(x)}{\alpha}\right)$.
\end{theorem}

\looseness -1 Theorem~\ref{thm:chance_reformulation} admits a simple interpretation. The quantity $A$ is the reward-weighted mass that the pre-trained model assigns to the infeasible set, and $B$ is the corresponding mass on the feasible set. If the feasible region already carries sufficient reward-weighted mass relative to the target chance level, that is $B/(A+B)\ge 1-\beta$, then $\lambda^\star=0$ and the chance constraint is inactive. Otherwise $\lambda^\star>0$ adds an explicit bonus to feasible samples, tilting the Boltzmann distribution toward the feasible set.
The practical consequence is that $\lambda^\star$ depends only on $p^{\mathrm{pre}}$, $r$, $g$ and $\alpha$, and not on the fine-tuned model. It can therefore be computed \emph{before} any fine-tuning, rather than through alternating primal--dual updates.


\subsection{Algorithm}\label{sec:alg}


\looseness -1 Theorem~\ref{thm:chance_reformulation} naturally yields the two-stage procedure: estimate the multiplier from pre-trained samples, then run a single KL-regularized fine-tuning with a modified reward.

\begin{wrapfigure}{r}{0.47\textwidth}
\vspace{-0.2cm}
\begin{minipage}{0.47\textwidth}
\begin{algorithm}[H]
   \caption{Chance Constrained Flow Optimization}
   \label{alg}
\begin{algorithmic}[1]
   \STATE {\bfseries Input:} Pre-trained model $u^{\text{pre}}$, reward $r(x)$.
   \STATE \textit{// Stage 1: Multiplier estimation}
   \STATE Generate $N$ samples $x_i \sim P^{\mathrm{pre}}$
   \STATE Evaluate the constraint satisfaction at $x_i$ and obtain a noisy feedback $\mathbf 1\{g(x_i)\le 0\}$
   \STATE Compute $\hat{A}, \hat{B}$ by \eqref{eq:ccfo-empirical-masses}
   \STATE Compute $\hat{\lambda} = \alpha\left[\log\frac{(1-\beta)\hat{A}}{\beta \hat{B}}\right]_+$
   \STATE \textit{// Stage 2: Fine-tuning with a feasibility bonus}
   \STATE Set $\widetilde r(x)=r(x)+\widehat\lambda s(x)$.
    \STATE $u^{*}\leftarrow
 \mathrm{FineTune}(u^{\mathrm{pre}},\widetilde r)$, solving \eqref{eq:ccfo-stage-two}.
   \STATE {\bfseries Output} $u^{*}$
\end{algorithmic}
\end{algorithm}
\end{minipage}
\vspace{-0.95in}
\end{wrapfigure}
\paragraph{Stage 1: Multiplier estimation.} Draw $x_1,\ldots,x_N\overset{\mathrm{i.i.d.}}{\sim}p^{\mathrm{pre}}$ and evaluate $r(x_i)$ and $\hat s(x_i)$. Compute
\begin{align}\label{eq:ccfo-empirical-masses}
\widehat A=\frac{1}{N}\sum_{i=1}^N
 e^{r(x_i)/\alpha}\bigl(1- s(x_i)\bigr), \nonumber \\
\widehat B=\frac{1}{N}\sum_{i=1}^N
 e^{r(x_i)/\alpha} s(x_i).
\end{align}
If $\widehat A=0<\widehat B$, set $\widehat\lambda=0$.
If $\widehat B=0$, there are no feasible samples collected, and this calls for a larger batch size and more sampling.
For $\widehat A,\widehat B>0$, the estimated multiplier is $\widehat\lambda
=\alpha\left[
\log\frac{(1-\beta)\widehat A}{\beta\widehat B}
\right]_+.$
The multiplier is positive when $\widehat B/(\widehat A+\widehat B)<1-\beta$, that is, when the estimated feasibility of the nominal reward-tilted distribution falls below the prescribed target. Its magnitude is precisely calculated based on the reward performance of feasible and infeasible samples.


\paragraph{Stage 2: Fine-tuning with a feasibility bonus.}
Once the multiplier is obtained, \AlgNameShort constructs a pseudo-reward $r(X)+\widehat\lambda s(X)$, and uses a compatible fine-tuning solver to solve 
\begin{equation}
\max_{p^\pi}\;
\mathbb E_{p^\pi}\!\left[r(X)+\widehat\lambda s(X)\right]
-\alpha D_{\mathrm{KL}}\!\left(p^\pi\|p^{\mathrm{pre}}\right).
\label{eq:ccfo-stage-two}
\end{equation}
\looseness -1 The pseudo-reward retains the original reward while assigning a constant bonus to feasible samples. The cost of \AlgNameShort is that of one unconstrained reward fine-tuning run, plus the sampling cost of Stage~1.

\paragraph{Remarks.}
By exploiting the binary structure of the chance constraint, \AlgNameShort decouples multiplier estimation from model adaptation, and so avoids alternating multiplier--model updates.
Two practical points are worth noting.
First, the guarantee of Theorem~\ref{thm:chance_reformulation} concerns the ideal target $p^\star$. In high-dimensional settings the solver may not realize this target, in which case $\widehat\lambda$ can be refined periodically using feasibility estimates from the current model. 
Second, the pseudo-reward is non-differentiable due to the indicator function, so the solver must accept non-differentiable rewards, as do reinforcement-learning methods such as DiffusionNFT \citep{zheng2025diffusionnft}. Alternatively, the indicator function can be replaced by a smooth surrogate such as a sigmoid, which enables gradient-based solvers such as Adjoint Matching \citep{domingo2024adjoint}. 



%% file: 5_theory.tex
\section{Theoretical Analysis}
\label{sec:ccfo-analysis}

\looseness -1 This section analyzes \AlgNameShort along three axes: the structure of the optimal distribution, the sensitivity of the ideal target to multiplier estimation errors, and to an approximate constraint oracle. 

Throughout we assume $\alpha>0$, $\beta\in(0,1)$, and $0<A,B<\infty$, with $A$ and $B$ as defined in Theorem~\ref{thm:chance_reformulation}. 
Let $F=\{x:s(x)=1\}$ and $F^c=\{x:s(x)=0\}$ denote the feasible and infeasible sets, and define
\begin{equation}
\frac{d\mu}{dp^{\mathrm{pre}}}(x)
=\frac{e^{r(x)/\alpha}}{A+B},
\qquad
h=\mu(F)=\frac{B}{A+B}.
\end{equation}
Here $\mu=p_0$ is the nominal reward-tilted distribution, the ideal target of \emph{unconstrained} reward fine-tuning, and $h$ is its feasibility probability. 
For $\lambda\geq0$, write
\begin{equation}
\frac{dp_\lambda}{dp^{\mathrm{pre}}}(x)
=\frac{\exp\!\left((r(x)+\lambda s(x))/\alpha\right)}
 {A+e^{\lambda/\alpha}B}.
\end{equation}
Thus, the optimal distribution characterized in Section~3.2 is
$p^\star=p_{\lambda^\star}$.

\subsection{Optimal distribution structure}
Because $s$ takes only two values, the target family is a one-parameter mixture of two \emph{fixed} conditional distributions.

\begin{proposition}[Mixture structure]\label{prop:ccfo-mixture}
For $\lambda\geq0$, we have
\begin{equation}
p_\lambda
=(1-h_\lambda)\mu(\cdot\mid F^c)
+h_\lambda\mu(\cdot\mid F), \quad h_\lambda=\frac{e^{\lambda/\alpha}h}
 {1-h+e^{\lambda/\alpha}h}.
\label{eq:ccfo-mixture}
\end{equation}
Moreover, the constrained optimum $p^\star=p_{\lambda^\star}$
satisfies $p^\star(F)=\max\{h,1-\beta\}$.
\end{proposition}

\looseness -1 The two mixture components do not depend on $\lambda$. Varying the feasibility bonus therefore changes only how often feasible samples are generated. In this sense \AlgNameShort enforces feasibility by reallocating probability mass between $F$ and $F^c$, while leaving the reward-driven preferences on each side untouched. The second claim makes the role of $\beta$ explicit. If the nominal target already meets the requirement, that is $h\ge 1-\beta$, then $\lambda^\star=0$ and $p^\star=\mu$. Otherwise the optimal bonus raises the feasible mass from $h$ to exactly $1-\beta$. This contrasts with an expected-value constraint $\mathbb{E}[g(X)]\le c$, where the induced feasibility probability is an implicit function of $c$, $r$ and $p^{\mathrm{pre}}$. We compare \AlgNameShort with gated reward fine-tuning, another common heuristic, in Appendix~\ref{sec:ccfo-gated}.

\looseness -1 We note that Proposition~\ref{prop:ccfo-mixture} describes the \emph{ideal} target $p^\star$. An approximate solver need not reproduce this structure, and the subsection below quantify two sources of errors.

\subsection{Sensitivity analysis}
\paragraph{Approximate dual multiplier.} Stage~1 replaces $A$ and $B$ by empirical estimates, so $\widehat\lambda\ne\lambda^\star$ in general. The next result shows the ideal target is Lipschitz in the multiplier.

\begin{proposition}[Sensitivity to the multiplier]
\label{prop:ccfo-sensitivity} 
Let $\alpha>0$, $\beta\in(0,1)$, $\lambda^\star=\alpha\Bigg[\log\frac{(1-\beta)A}{\beta B}\Bigg]_+,$ and $\widehat\lambda=\alpha\left[\log\frac{(1-\beta)\widehat A}{\beta\widehat B}\right]_+$.
Then, we have $\|p_{\hat\lambda}-p_{\lambda^\star}\|_{\mathrm{TV}}
 \le \frac{|\hat\lambda-\lambda^\star|}{4\alpha} \le \frac{1}{4}\left|
\log\frac{\hat A}{A}-\log\frac{\hat B}{B}
\right|.$
\end{proposition}

\looseness -1 Two consequences are worth noting. First, only the relative errors of $\widehat A$ and $\widehat B$ matter, and a common multiplicative bias in both estimates cancels exactly. Second, since total variation bounds the difference of any event probability, taking the event to be $F$ gives a direct guarantee on the realized feasibility of the ideal target, $p_{\widehat\lambda}(F)\;\ge\;(1-\beta)-\bigl\|p_{\widehat\lambda}-p_{\lambda^\star}\bigr\|_{\mathrm{TV}}$. Under a boundedness condition on $e^{r(X)/\alpha}$, the right-hand side of Proposition~\ref{prop:ccfo-sensitivity} is $O(N^{-1/2})$ with high probability, where $N$ is the Stage~1 sample size. Appendix~\ref{app:ccfo-finite-sample} states the assumptions, the explicit constants, and the derivation.

\paragraph{Approximate constraint evaluation.}
\looseness -1 In practice feasibility is often assessed by a surrogate oracle: a learned classifier, a predicted structure, or the smooth relaxation of $s$ discussed in Section~\ref{sec:alg}. Let $\widehat g$ be a measurable approximation of $g$ and $\widehat s(x)=\mathbf 1\{\widehat g(x)\le 0\}$. To isolate this effect from multiplier error, we fix $\lambda$ and compare $p_\lambda$ with the target induced by the surrogate $\frac{d\widehat p_\lambda}{d\mu}(x)=\frac{e^{\lambda\widehat s(x)/\alpha}}{\mathbb E_\mu\bigl[e^{\lambda\widehat s(X)/\alpha}\bigr]}.
$.

\begin{proposition}[Sensitivity to approximate constraint functions]
\label{prop:g_oracle_sensitivity}
Define the reward-weighted disagreement $\delta_g=\mathbb E_\mu[|s(X)-\hat s(X)|] =\frac{\mathbb E_{p^{\mathrm{pre}}} [e^{r(X)/\alpha}|s(X)-\hat s(X)|]}{A+B}.$
Then, for every $\lambda\geq0$, $\|\widehat p_\lambda-p_\lambda\|_{\mathrm{TV}}
\leq\bigl(e^{\lambda/\alpha}-1\bigr)\delta_g.$
\end{proposition}

\looseness -1 The error is controlled by the oracle's disagreement with the truth measured under $\mu$, not under $p^{\mathrm{pre}}$. Mistakes on high-reward samples are therefore weighted more heavily, which is intuitive: those are the samples the fine-tuned model is most likely to produce. The factor $e^{\lambda/\alpha}-1$ vanishes at $\lambda=0$, where both targets equal $\mu$. A demanding chance level thus places a correspondingly higher demand on oracle accuracy.

%% file: 6_experiment.tex
\section{Experiments}
\looseness -1 We evaluate \AlgNameShort on the task of adapting pre-trained generative models to maximize reward under a chance constraint.
We present two types of experiments:  (i) Illustrative and visually interpretable settings to provide insights about different methods, and (ii) High-dimensional real-world applications, including (a) text-to-image generation, and (b) biochemical design tasks over protein sequences. Additional experimental details are provided in Appendix \ref{sec:experimental_details}.

\paragraph{Baselines.}
\looseness -1 \textbf{Reward FT} maximizes reward with no constraint. \textbf{Gated Reward FT} is a heuristic that replaces $r$ with the gated reward $r(x)\mathbf 1\{g(x)\le 0\}$; Appendix~\ref{sec:ccfo-gated} compares it with \AlgNameShort at the level of ideal targets. \textbf{CFO} \citep{gutjahr2025constrained} maximizes expected reward under an expected-value constraint $\mathbb E[g(X)]\le c$. 
\textbf{CGM} \citep{smith2025calibrating} handles distributional \emph{equality} constraints without reward maximization and is therefore not directly applicable to our setting. For comparison, we augment its original algorithm with reward maximization and report the adapted \textbf{Augmented CGM-relax}.

\subsection{2D Examples}
\begin{figure}
    \centering
    \includegraphics[width=0.9\linewidth]{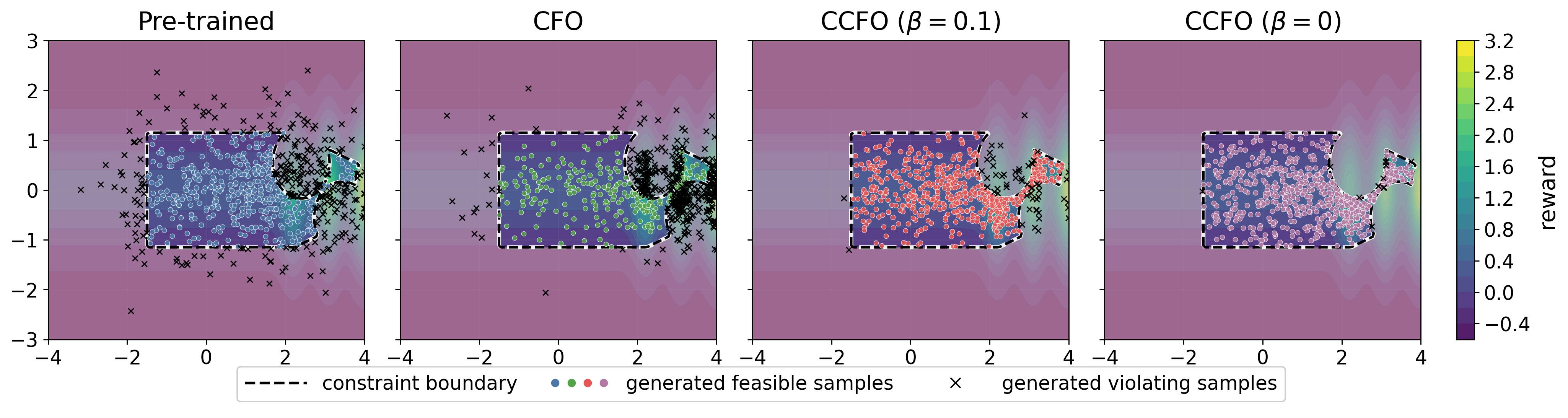}
    \vspace{-0.5cm}
    \caption{An illustrative 2D ``striped tunnel''example. \AlgNameCFO satisfies an expected constraint but retains substantial infeasible mass; \AlgNameShort explicitly controls feasibility through $\beta$.}
    \label{fig:2D_illustration_striped}
    \vspace{-0.4cm}
\end{figure}

\looseness -1 We first use a two-dimensional illustrative example to illustrate how the constraint formulation affects the generated distribution. We take a four-component Gaussian mixture as the pre-trained distribution and optimize probability masses on a uniform grid, using the same KL regularization coefficient for all methods. The feasible set, defined by $g(x)\leq0$, is a triangular corridor intersected with a horizontal band, with circular exclusion zones removed. The reward increases along vertical stripes toward the right, including regions that overlap the exclusions. This creates a trade-off between expected reward and feasibility.

\begin{wrapfigure}{r}{0.4\columnwidth}
\vspace{-0.6cm}
\begin{center}
\centerline{\includegraphics[width=0.4\columnwidth]{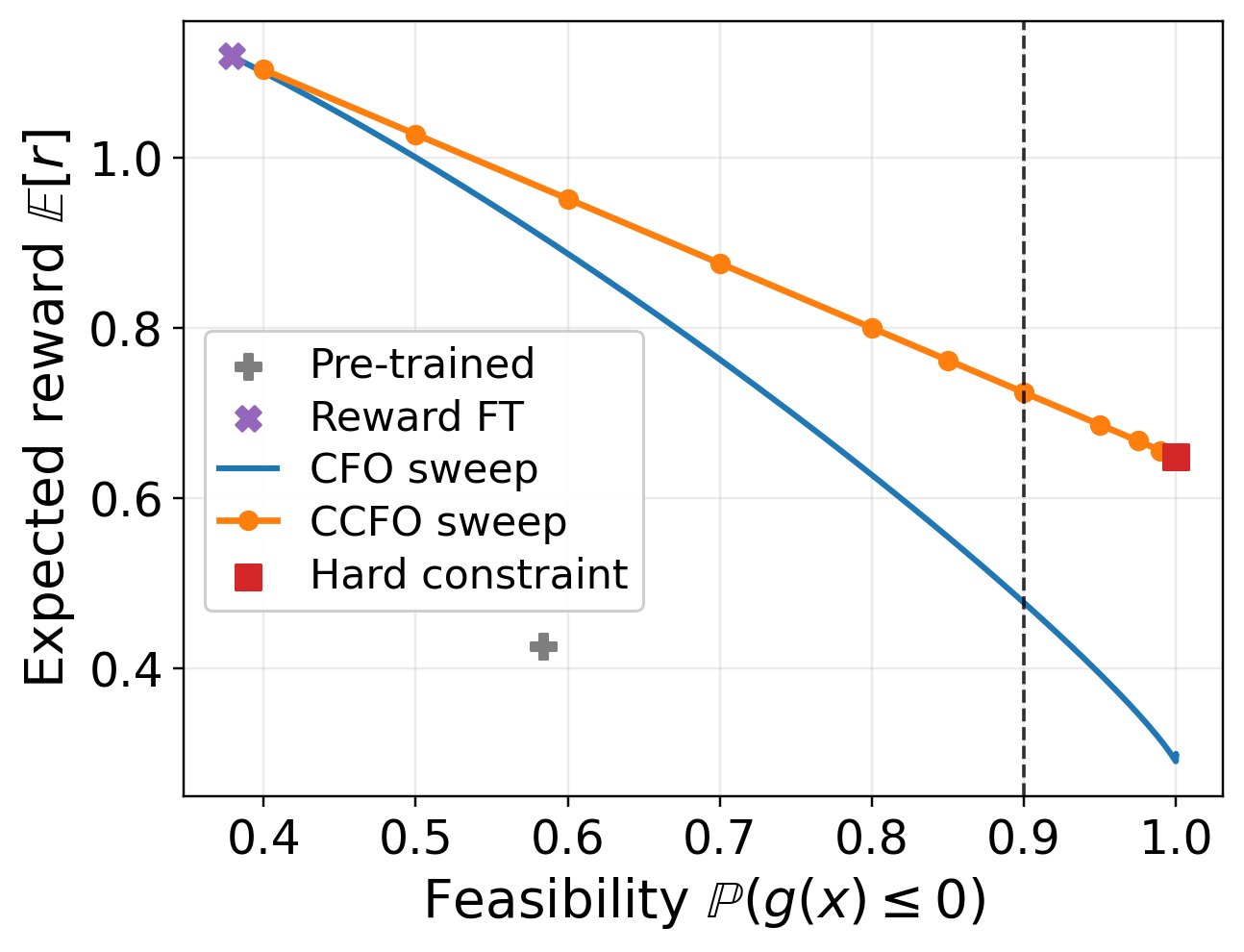}}
\caption{Reward--feasibility trade-offs in the 2D example.}
\label{fig:2D_pareto_striped}
\end{center}
\vspace{-0.8cm}
\end{wrapfigure}
\looseness -1 Fig.~\ref{fig:2D_illustration_striped} compares the pre-trained distribution, unconstrained reward fine-tuning, \AlgNameCFO with $\mathbb E[g(X)]\le 0$, and \AlgNameShort with budgets $\beta=0.1$ and $\beta=0$. Although \AlgNameCFO satisfies its expected constraint exactly, only $38.3\%$ of its probability mass is feasible: negative constraint values at feasible points offset positive values at infeasible ones, so frequent violations coexist with compliance in expectation. \AlgNameShort instead controls this frequency directly, attaining $90\%$ feasibility at $\beta=0.1$ and confining the distribution to the feasible set at $\beta=0$.

\looseness -1 Sweeping \AlgNameCFO's expected-constraint threshold and \AlgNameShort's feasibility target also reveals a better reward--feasibility trade-off for \AlgNameShort, as shown in Fig.~\ref{fig:2D_pareto_striped}. At matched $90\%$ feasibility, \AlgNameShort achieves an expected reward of $0.733$, compared with $0.480$ for \AlgNameCFO. \AlgNameShort adjusts the mass assigned to the feasible set while preserving the reward-tilted conditional distributions; tightening \AlgNameCFO's threshold instead favors more negative constraint values, which can sacrifice reward within the feasible set.

\subsection{Text-to-Image Generation}

\begin{wrapfigure}{r}{0.48\columnwidth}
\vspace{-0.6cm}
\begin{center}
\centerline{\includegraphics[width=0.48\columnwidth]{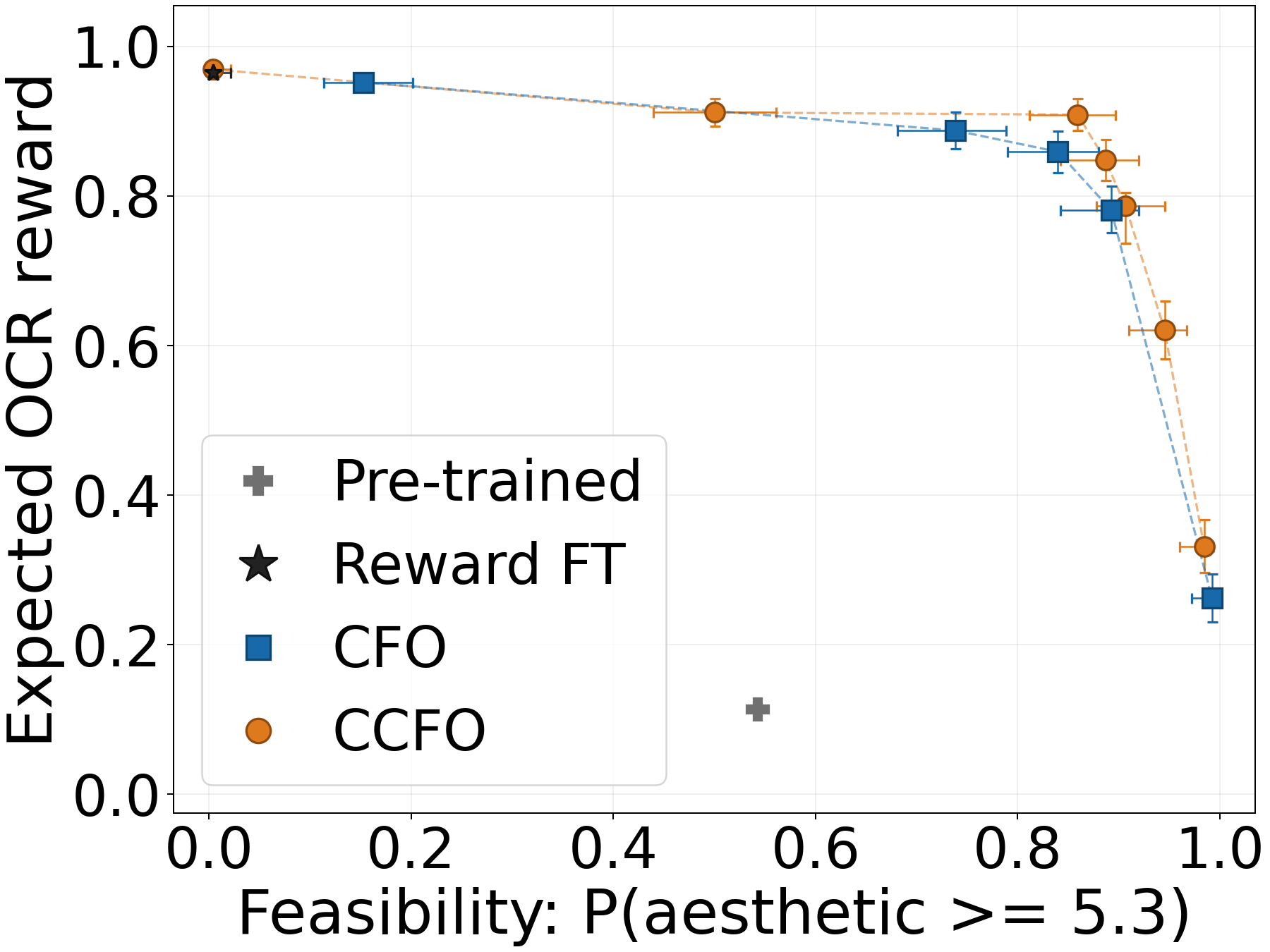}}
\caption{Reward--feasibility trade-offs in text-to-image generation. \AlgNameShort achieves a better Pareto frontier than \AlgNameCFO.}
\label{fig:image_pareto}
\end{center}
\vspace{-0.8cm}
\end{wrapfigure}
\looseness -1 To assess the efficacy of our \AlgNameShort in real-world applications, we apply it to high-dimensional text-to-image generation using Stable-Diffusion 3.5 \citep{esser2024scaling}. 
We optimize the optical 
character recognition (OCR) score, which measures the accuracy of visual text rendering, while imposing a chance constraint on the Aesthetic score \citep{schuhmann2022laion}. Writing $a(x)$ for the Aesthetic score, we set $g(x)=\tau-a(x)$ with $\tau=5.3$, so a sample is feasible when $a(x)\ge\tau$; the threshold is selected as the median Aesthetic score of pre-trained samples (5.3). This is a setting where the two objectives genuinely conflict, since sharpening text rendering tends to degrade visual quality, as shown in \citep{jin2025inference}.
We adopt DiffusionNFT \citep{zheng2025diffusionnft} as the solver.
All fine-tuning methods use the same computational budget, and are evaluated based on $4096$ generated images over three seeds.
Beyond OCR and feasibility, we report ImageReward \citep{xu2023imagereward} for human preference, ClipScore \citep{hessel2021clipscore} for text-image consistency, and HPSv2 \citep{wu2023human} for domain generalization.

\begin{wrapfigure}{r}{0.48\columnwidth}
\vspace{-0.6cm}
\begin{center}
\centerline{\includegraphics[width=0.48\columnwidth]{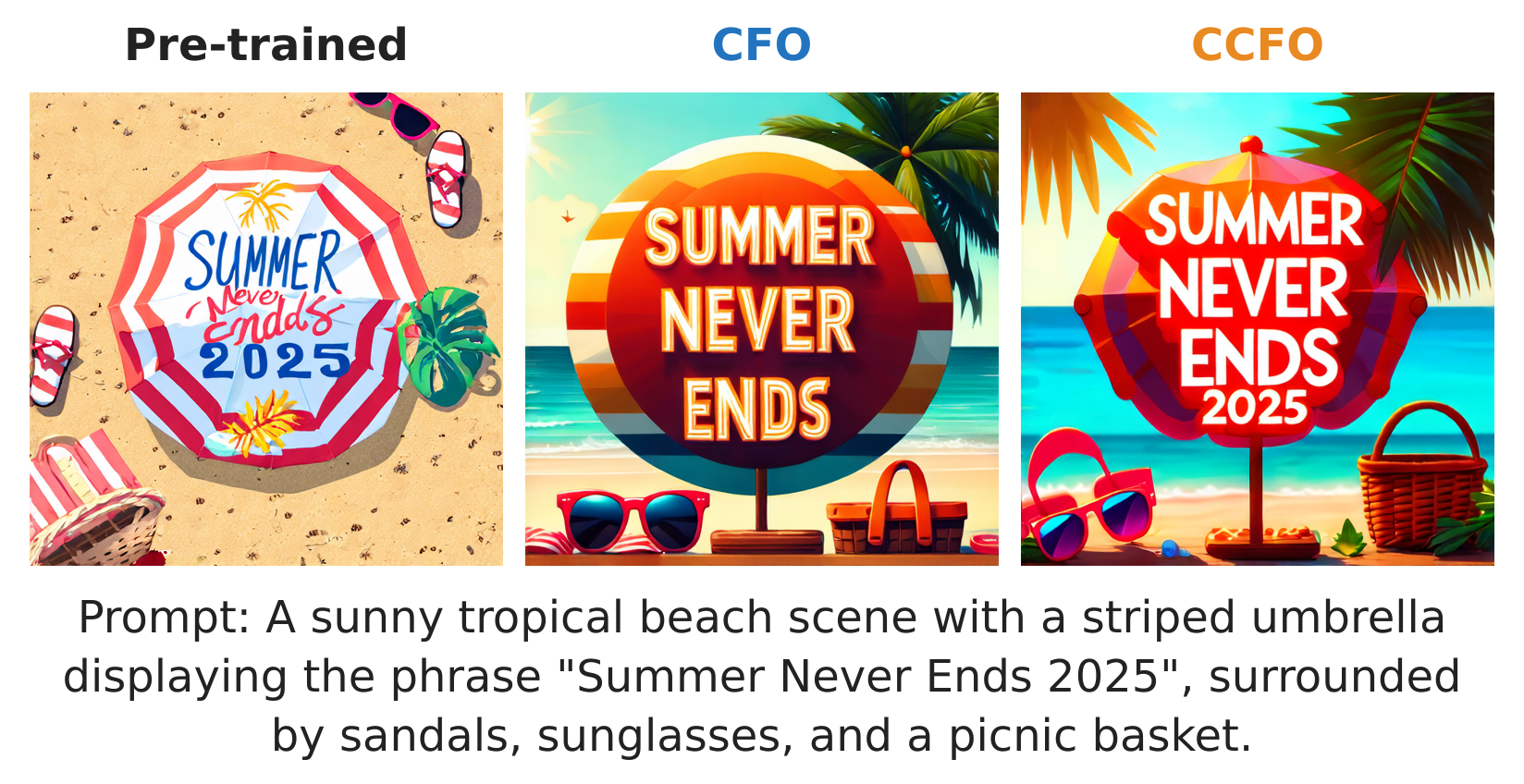}}
\caption{Qualitative comparison of generated samples. \AlgNameShort renders visual text more accurately than \AlgNameCFO.}
\label{fig:vis_umbrella}
\end{center}
\vspace{-0.8cm}
\end{wrapfigure}
\looseness -1 Fig.~\ref{fig:image_pareto} compares the empirical reward--feasibility trade-offs. Unconstrained reward fine-tuning (\AlgNameRewardFT) achieves a high OCR score but drives aesthetic feasibility to be around 0, confirming these two metrics conflict with each other. Among the constrained methods, \AlgNameShort dominates \AlgNameCFO: at comparable probabilities of satisfying the Aesthetic constraint, \AlgNameShort renders text more accurately. Fig.~\ref{fig:vis_umbrella} illustrates this for a prompt requesting the phrase ``Summer Never Ends 2025'' on a beach umbrella, where \AlgNameShort renders the full phrase and \AlgNameCFO drops ``2025''.
\looseness -1 Table~\ref{tab:image_results} reports the quantitative comparison. Gated \AlgNameRewardFT attains the highest feasibility. The price is that it discards the information carried by high-reward samples that violate the constraint, and its OCR score stalls at $0.617$. \AlgNameShort exploits those samples instead, reaching the highest OCR score of $0.789$ while still holding feasibility at $90.67\%$. The same ordering holds for OCR restricted to feasible samples. Besides, \AlgNameShort also attains the best ImageReward and HPSv2, indicating that the feasibility bonus does not come at the cost of overall perceptual quality.

\begin{table}
\caption{Quantitative comparison on text-to-image generation. Each run is evaluated over 4096 generated samples averaged over 3 seeds. }
\label{tab:image_results}
\centering
\resizebox{\textwidth}{!}{
\begin{tabular}{lcccccc}
\toprule
Method
& \shortstack{Mean OCR $\uparrow$ \\ {\small (all)}} 
& \shortstack{Feasibility (\%) $\uparrow$ \\
  {\small $\mathbb{P}(\text{aesthetic} \geq 5.3)$}}
& \shortstack{Mean OCR $\uparrow$ \\ {\small (given feasible)}}
& \shortstack{ImageReward $\uparrow$ \\ \; }
& \shortstack{HPS $\uparrow$   \\ \; }
& \shortstack{ClipScore $\uparrow$\\ \; } \\
\midrule
Pre-trained
& $0.114_{\pm 0.010}$
& $54.03_{\pm 0.34}$
& $0.091_{\pm 0.004}$
& $-0.342_{\pm 0.012}$
& $0.203_{\pm 0.001}$
& $0.265_{\pm 0.001}$ \\

Gated \AlgNameRewardFT
& $0.617_{\pm 0.006}$
& $\mathbf{93.20}_{\pm 0.69}$
& $0.621_{\pm 0.007}$
& $0.293_{\pm 0.008}$
& $0.239_{\pm 0.001}$
& $0.282_{\pm 0.001}$ \\

\AlgNameACGM
& $0.568_{\pm 0.005}$
& $81.75_{\pm 0.61}$
& $0.517_{\pm 0.007}$
& $0.293_{\pm 0.019}$
& $0.243_{\pm 0.001}$
& $0.278_{\pm 0.001}$ \\

\AlgNameCFO
& $0.782_{\pm 0.009}$
& $89.26_{\pm 1.34}$
& $0.789_{\pm 0.007}$
& $0.418_{\pm 0.015}$
& $0.242_{\pm 0.006}$
& $\mathbf{0.285}_{\pm 0.007}$ \\
\midrule
\AlgNameShort
& $\mathbf{0.789}_{\pm 0.009}$
& $90.67_{\pm 0.88}$
& $\mathbf{0.795}_{\pm 0.003}$
& $\mathbf{0.431}_{\pm 0.016}$
& $\mathbf{0.244}_{\pm 0.001}$
& $0.278_{\pm 0.001}$ \\
\bottomrule
\end{tabular}
}
\vspace{-0.3cm}
\end{table}

\subsection{Protein Design}

\begin{figure}
    \centering
    \includegraphics[width=0.87\linewidth]{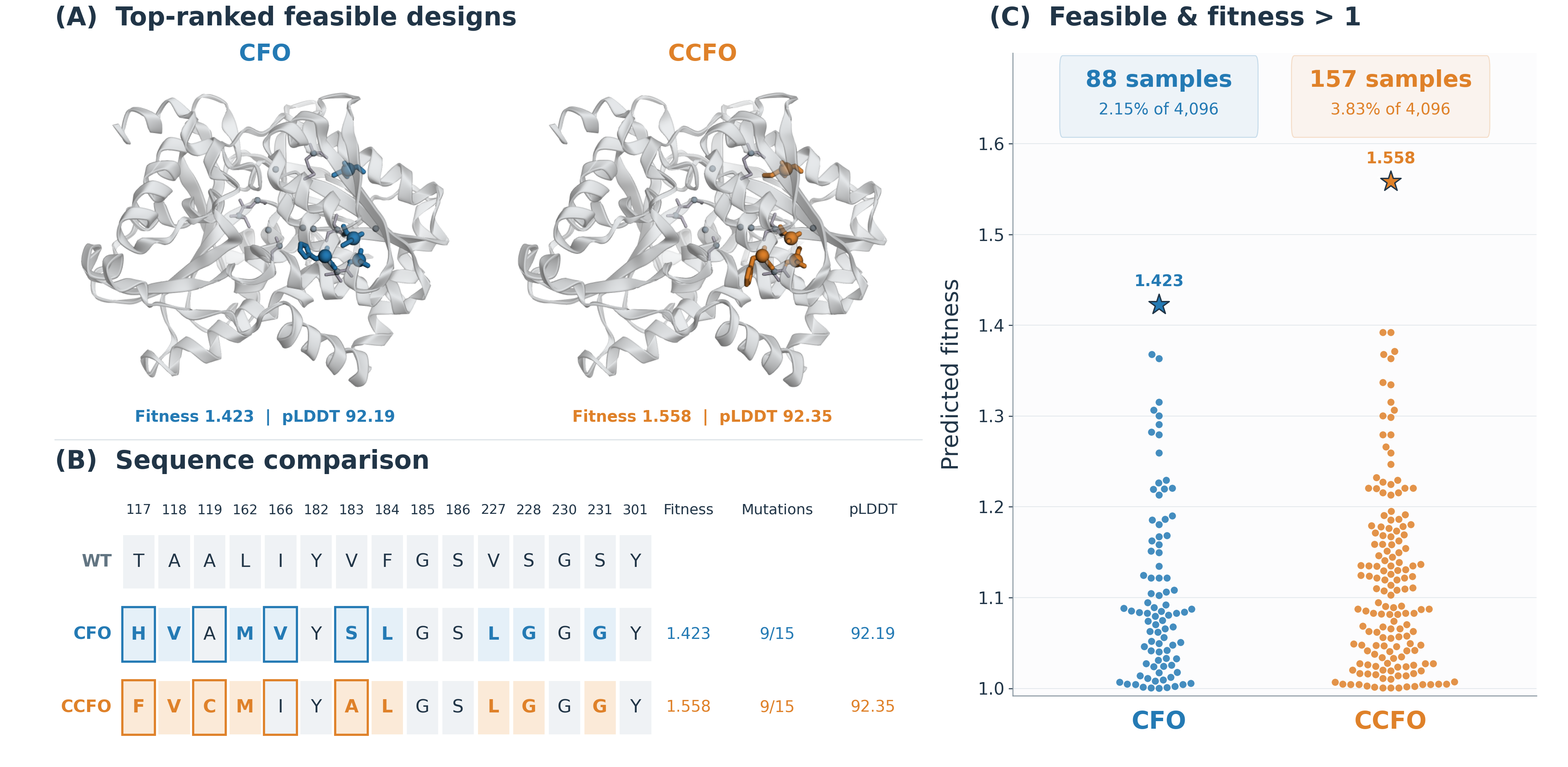}
    \caption{Qualitative comparison of \AlgNameCFO and \AlgNameShort on TrpB protein generation. \textbf{A}: ESMFold structures of the top-ranked feasible designs, with mutated residues highlighted. \textbf{B}: Sequence comparison at the 15 design positions relative to the wild-type sequence. \textbf{C}: 
    Generated feasible sequences with fitness above that of WT ($f>1$).
    \AlgNameShort generates more feasible and high-fitness candidates. \AlgNameShort discovers a top protein sequence that has higher fitness and pLDDT than \AlgNameCFO. }
    \label{fig:visualize:protein}
    \vspace{-0.5cm}
\end{figure}

\looseness -1 We further evaluate \AlgNameShort on protein sequence generation using the continuous ESM diffusion model from SGPO \citep{yang2026steering}.
We consider the TrpB enzyme dataset \citep{johnston2024combinatorially}, in which each protein has a length of 389 and 15 residues are designable.
The task is to maximize the protein fitness, which measures the catalytic activity of TrpB for its native reaction.
We require the generated sequences to be sufficiently novel relative to the wild type (WT), and declare a sample feasible when its mutation distance from WT satisfies $d\ge 8$.
Our goal is therefore to improve fitness while maintaining a high probability of generating sufficiently mutated sequences.

We evaluate each method using 4096 generated samples over three independent runs.
Besides mean fitness (over all and over feasible samples) and feasibility,  we report sequence diversity as the per-site entropy over the 15 design positions, and the number of \emph{distinct} designs that are both feasible and high-fitness ($f>1$), which is the quantity a design campaign ultimately cares about. We also compute pLDDT with ESMFold \citep{lin2023evolutionary} as a proxy for structural confidence. 
As anticipated by the remark in Section~\ref{sec:alg}, the indicator provides a sparse training signal in this discrete setting, so we use the optional refinement there: $\widehat\lambda$ is initialized from the closed-form estimate and then adjusted periodically from the current model's feasibility, and the indicator is partially smoothed at the highest feasibility targets. Appendix~\ref{sec:protein_design} gives the details.

\begin{wrapfigure}{r}{0.4\columnwidth}
\vspace{-0.6cm}
\begin{center}
\centerline{\includegraphics[width=0.4\columnwidth]{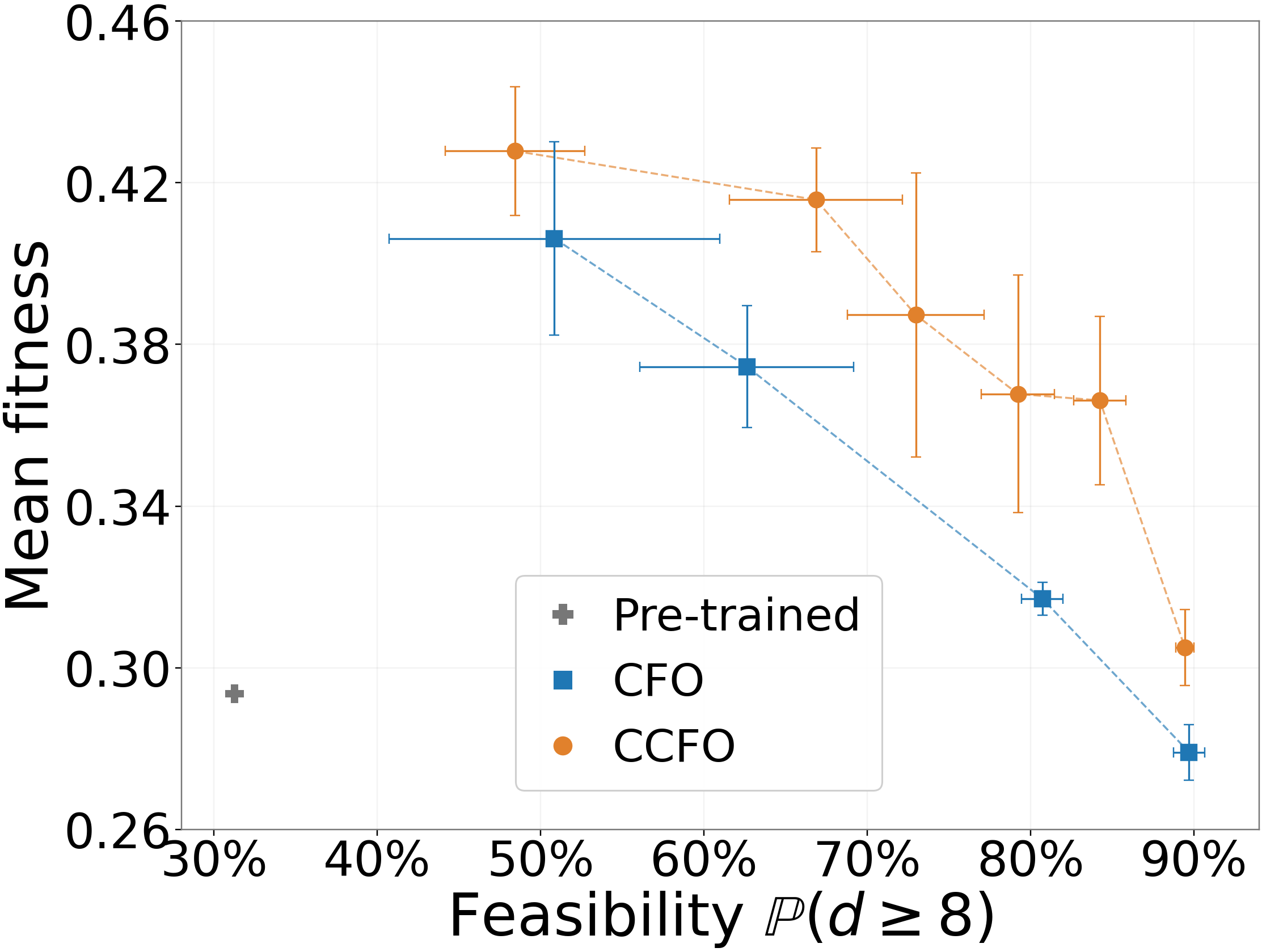}}
\caption{Fitness--feasibility trade-offs on TrpB protein generation.
    \AlgNameShort maintains higher mean fitness than \AlgNameCFO at comparable feasibility.}
\label{fig:protein_pareto}
\end{center}
\vspace{-0.8cm}
\end{wrapfigure}

\looseness -1 Fig.~\ref{fig:protein_pareto} compares the empirical fitness--feasibility frontiers. As the requirement is tightened, both methods shift probability mass onto sequences with $d\ge 8$ at the cost of mean fitness, but \AlgNameShort remains above \AlgNameCFO throughout the evaluated range.
Table~\ref{tab:trpb} provides the quantitative comparison.  
\AlgNameShort achieves the highest mean fitness $0.392$ and simultaneously the highest feasibility $82.30\%$. It is also best on mean fitness among feasible samples.
The diversity of \AlgNameShort is also comparable to that of the pre-trained model. The practically decisive column is the last one, where \AlgNameShort yields $142$ distinct feasible and high-fitness designs, against $94$ for the strongest baseline.
Fig.~\ref{fig:visualize:protein} makes this concrete for one run: $157$ \AlgNameShort samples are both feasible and above WT fitness, compared with $88$ for \AlgNameCFO, and \AlgNameShort's top-ranked feasible design has the higher fitness and higher ESMFold confidence.
Together, these results demonstrate \AlgNameShort's ability to discover feasible and high-fitness protein sequences.


\begin{table}
\caption{Quantitative comparison on TrpB protein generation.
Feasibility requires a mutation distance of at least 8 from the wild-type protein.
Here, ``hit'' denotes generated samples with predicted fitness greater than that of the wild type ($f>1$).
The last column reports the number of distinct feasible and high-fitness designs among 4096 samples.
}
\label{tab:trpb}
\centering
\resizebox{\textwidth}{!}{
\begin{tabular}{lccccccc}
\toprule
Method
& \shortstack{Mean fitness $\uparrow$ \\ {\small (all)}}
& \shortstack{Feasibility $\uparrow$ \\ {\small (\%)}}
& \shortstack{Mean fitness $\uparrow$ \\ {\small (given feasible)}}
& \shortstack{pLDDT $\uparrow$ \\ \; }
& \shortstack{Diversity $\uparrow$ \\ {\small (all; bits/site)}}
& \shortstack{Diversity $\uparrow$ \\ {\small (given feasible; bits/site)}}
& \shortstack{Distinct designs $\uparrow$ \\ {\small (feasible \& hit)}} \\
\midrule
Pre-trained
& $0.318_{\pm0.005}$
& $34.64_{\pm0.75}$
& $0.175_{\pm0.006}$
& $\mathbf{92.46}_{\pm0.04}$
& $1.656_{\pm0.010}$
& $\mathbf{2.024}_{\pm0.013}$
& $12_{\pm2.3}$ \\

Gated \AlgNameRewardFT
& $0.369_{\pm0.005}$
& $44.15_{\pm0.61}$
& $0.345_{\pm0.011}$
& $92.37_{\pm0.04}$
& $1.390_{\pm0.008}$
& $1.727_{\pm0.015}$
& $46_{\pm4.4}$ \\

\AlgNameACGM
& $0.358_{\pm0.007}$
& $74.61_{\pm0.69}$
& $0.348_{\pm0.006}$
& $92.33_{\pm0.05}$
& $1.688_{\pm0.008}$
& $1.752_{\pm0.008}$
& $94_{\pm10.2}$ \\

\AlgNameCFO
& $0.331_{\pm0.005}$
& $79.57_{\pm0.65}$
& $0.312_{\pm0.005}$
& $92.41_{\pm0.04}$
& $\mathbf{1.763}_{\pm0.007}$
& $1.802_{\pm0.007}$
& $84_{\pm7.8}$ \\

\midrule
\AlgNameShort
& $\mathbf{0.392}_{\pm0.005}$
& $\mathbf{82.30}_{\pm0.60}$
& $\mathbf{0.384}_{\pm0.006}$
& $92.34_{\pm0.05}$
& $1.657_{\pm0.007}$
& $1.703_{\pm0.007}$
& $\mathbf{142}_{\pm16.3}$ \\
\bottomrule
\end{tabular}}
\end{table}

%% file: 7_conclusion.tex
\section{Related Works}

\paragraph{Fine-tuning of diffusion and flow models.}
Reward-guided adaptation of pre-trained diffusion and flow models can be solved by stochastic optimal control methods \citep{tang2024fine,uehara2024fine,berner2022optimal} or reinforcement learning approaches \citep{liu2026flow,zheng2025diffusionnft}. These solvers have been adopted as subroutines to tackle fine-tuning problems beyond expected-reward maximization, including manifold exploration \citep{de2025provable}, model merging \citep{de2026unified} and optimization of distributional objectives \citep{wang2026efficient,de2025flow}. However, most existing methods optimize a scalar reward or a fixed weighted combination of rewards, and therefore do not explicitly guarantee that the fine-tuned distribution satisfies feasibility constraints.
This limitation is especially pronounced when the desired properties conflict with one another.
\AlgNameShort addresses this gap by maximizing rewards while explicitly controlling the feasibility of generated samples. Moreover, our reformulation of the chance constrained problem is agnostic to the underlying data modality (continuous, discrete, or mixed), so \AlgNameShort can be applied to any data type.


\paragraph{Constrained sampling.} Our work is related to the constrained sampling methods \citep{zhang2026constrained,xiao2025safediffuser,liang2025chance}, which enforce constraints at inference time while keeping the pre-trained model fixed.
For example, \citet{liang2025chance} use chance constraints to construct a training-free projection rule for inference-time sampling. Despite the relevant terminology, \AlgNameShort addresses a different problem: rather than modifying the sampling trajectory, it fine-tunes the generative model so that the resulting distribution directly satisfies a prescribed constraint-satisfaction probability. Consequently, constrained sampling methods impose feasibility through inference-time corrections, whereas \AlgNameShort internalizes the constraint through model adaptation and retains standard sampling at inference.

\paragraph{Fine-tuning under distribution-level constraints.}
Our work is closely related to fine-tuning generative models under distribution-level constraints \citet{khalafi2026composition,gutjahr2025constrained,smith2025calibrating}. \citet{khalafi2026composition} study fine-tuning with expected inequality constraints, whereas \citet{smith2025calibrating} seek the KL-closest distribution that matches prescribed statistics through equality constraints.
In addition to constrained generation considered in these two works, \AlgNameShort additionally performs reward-driven optimization.
Perhaps the closest problem is constrained generative optimization (CGO) considered in \citep{gutjahr2025constrained}, which maximizes expected reward subject to an expected inequality constraint.
Since a chance constraint can be written as an expectation of the binary indicator, \AlgNameShort falls within this broader CGO framework.
However, \citet{gutjahr2025constrained} handle expected constraints through sequential fine-tuning and updates of the associated Lagrange multiplier, whereas \AlgNameShort exploits the binary indicator structure to derive the closed-form expression for the optimal multiplier and only requires a single fine-tuning run. Moreover, although CGO represents chance constraints through an indicator constraint function, they do not consider the applications of probabilistic feasibility control, which is the central focus of this paper.

\section{Conclusion}

We introduced \AlgNameShort, a framework for fine-tuning diffusion and flow models under probabilistic feasibility requirements. By exploiting the binary structure of chance constraints, we derived a closed-form optimal dual multiplier and reduced the constrained optimization problem to a lightweight estimation followed by one KL-regularized fine-tuning run with a modified reward.
We further characterized the optimal target distribution and established sensitivity guarantees with respect to multiplier estimation and approximate constraint evaluations.
Experiments on 2D illustrative examples, text-to-image generation, and protein sequence design demonstrate improved reward--feasibility trade-offs over existing baselines.
These results provide a simple and scalable route toward incorporating probabilistic requirements into generative-model adaptation. A current limitation is that our closed-form characterization exploits the binary structure of a single chance constraint. Extending \AlgNameShort to multiple simultaneous chance constraints, where the dual variables become coupled, is an important direction for future work.

\section*{Acknowledgments} 
This work was partially supported by the Swedish Research Council Distinguished Professor Grant (2017-01078), Knut and Alice Wallenberg Foundation Wallenberg Scholar Grant, and Swedish Strategic Research Foundation SUCCESS Grant FUS21-0026. 
Riccardo De Santi was supported in part by an ETH AI Center doctoral fellowship and a Google PhD Fellowship. The project has received funding from the Swiss National Science Foundation under NCCR Catalysis (grant number 180544 and 225147) and NCCR Automation (grant agreement 51NF40 180545), National Centres of Competence in Research funded by the Swiss National Science Foundation.
Computational resources were provided by the National Academic Infrastructure for Supercomputing in Sweden (NAISS) at C3SE, partially funded by the Swedish Research Council under Grant Agreement No. 2022-06725.

%% file: Appendix.tex
\section{Proofs for Chance Constrained Flow Optimization}\label{app:proof}

\subsection{Proof of Theorem~\ref{thm:chance_reformulation}}

Recall that
\(s(x):=\mathbf 1\{g(x)\le 0\}\).
Then \(s\) takes values in \(\{0,1\}\).
By definition of \(s\),
\[
\E_p[s(X)]
=
\E_p[\mathbf 1\{g(X)\le 0\}]
=
\mathbb P_{X\sim p}(g(X)\le 0).
\]
Therefore the primal chance-constrained problem
\begin{align}
\label{eq:primal_cc_proof}
V_{\mathrm{cc}}
:=
\sup_{p\ll p^{\mathrm{pre}}}
\Bigl\{
\E_p[r(X)]-\alpha D_{\mathrm{KL}}(p\|p^{\mathrm{pre}})
\Bigr\}
\quad\text{s.t.}\quad
\mathbb P_{X\sim p}(g(X)\le 0)\ge 1-\beta
\end{align}
is equivalent to
\begin{align}
\label{eq:primal_cc_indicator_proof}
V_{\mathrm{cc}}
=
\sup_{p\ll p^{\mathrm{pre}}}
\Bigl\{
\E_p[r(X)]-\alpha D_{\mathrm{KL}}(p\|p^{\mathrm{pre}})
\Bigr\}
\quad\text{s.t.}\quad
\E_p[s(X)]\ge 1-\beta.
\end{align}

For \(\lambda\ge 0\), define the Lagrangian
\[
\mathcal L(p,\lambda)
=
\E_p[r(X)]-\alpha D_{\mathrm{KL}}(p\|p^{\mathrm{pre}})
+\lambda\bigl(\E_p[s(X)]-(1-\beta)\bigr).
\]
Equivalently,
\[
\mathcal L(p,\lambda)
=
\E_p[r(X)+\lambda s(X)]
-\alpha D_{\mathrm{KL}}(p\|p^{\mathrm{pre}})
-\lambda(1-\beta).
\]
Hence, for each fixed \(\lambda\ge 0\),
\begin{align}
\label{eq:inner_problem_lambda}
\sup_{p\ll p^{\mathrm{pre}}}\mathcal L(p,\lambda)
=
\sup_{p\ll p^{\mathrm{pre}}}
\Bigl\{
\E_p[r(X)+\lambda s(X)]
-\alpha D_{\mathrm{KL}}(p\|p^{\mathrm{pre}})
\Bigr\}
-\lambda(1-\beta).
\end{align}

Fix \(\lambda\ge 0\), and define
\[
f_\lambda(x):=r(x)+\lambda s(x).
\]
Since \(0\le s(x)\le 1\), we have
\[
e^{f_\lambda(x)/\alpha}
=
\exp\!\left(\frac{r(x)+\lambda s(x)}{\alpha}\right)
\le
e^{\lambda/\alpha}e^{r(x)/\alpha}.
\]
By the assumption \(\E_{p^{\mathrm{pre}}}[e^{r(X)/\alpha}]<\infty\), it follows that
\[
Z(\lambda)
:=
\E_{p^{\mathrm{pre}}}\!\left[e^{f_\lambda(X)/\alpha}\right]
<
\infty.
\]

Since $\sup_{p\ll p^{\mathrm{pre}}}
\Bigl\{
\E_p[f_\lambda(X)]-\alpha D_{\mathrm{KL}}(p\|p^{\mathrm{pre}})
\Bigr\}$ is a linear generative optimization problem, its optimal value is $\alpha\log Z(\lambda)$, and the optimal distribution satisfies 
\begin{align}
\label{eq:lambda_optimizer_density}
\frac{dp_\lambda^*}{dp^{\mathrm{pre}}}(x)
=
\frac{e^{f_\lambda(x)/\alpha}}{Z(\lambda)}
=
\frac{
\exp\!\left(\frac{r(x)+\lambda s(x)}{\alpha}\right)
}{
\E_{p^{\mathrm{pre}}}\!\left[
\exp\!\left(\frac{r(X)+\lambda s(X)}{\alpha}\right)
\right]
}.
\end{align}

Then, we have
\[
\sup_{p\ll p^{\mathrm{pre}}}\mathcal L(p,\lambda)
=
\alpha\log
\E_{p^{\mathrm{pre}}}\!\left[
\exp\!\left(\frac{r(X)+\lambda s(X)}{\alpha}\right)
\right]
-\lambda(1-\beta)
=
G(\lambda).
\]

By weak duality, for every \(\lambda\ge 0\) and every feasible \(p\),
\[
\E_p[r(X)]-\alpha D_{\mathrm{KL}}(p\|p^{\mathrm{pre}})
\le
\mathcal L(p,\lambda)
\le
\sup_{Q\ll p^{\mathrm{pre}}}\mathcal L(Q,\lambda)
=
G(\lambda).
\]
Taking the supremum over feasible \(P\) yields
\[
V_{\mathrm{cc}}\le G(\lambda), \qquad \forall \lambda\ge 0.
\]
Therefore
\[
V_{\mathrm{cc}}\le \inf_{\lambda\ge 0}G(\lambda).
\]

Under the standard Slater-type feasibility condition for \eqref{eq:primal_cc_indicator_proof}, strong duality holds for this concave maximization problem with affine constraint; hence
\[
V_{\mathrm{cc}}=\inf_{\lambda\ge 0}G(\lambda).
\]
Thus the original chance-constrained problem is equivalent to the one-dimensional convex optimization problem
\[
\min_{\lambda\ge 0}G(\lambda).
\]

In what follows, we characterize the optimal solution of $\min_{\lambda \geq 0} G(\lambda)$.
Since \(s(x)=\mathbf 1\{g(x)\le 0\}\), we have
\[
\exp\!\left(\frac{r(x)+\lambda s(x)}{\alpha}\right)
=
e^{r(x)/\alpha}\mathbf 1\{g(x)>0\}
+
e^{\lambda/\alpha}e^{r(x)/\alpha}\mathbf 1\{g(x)\le 0\}.
\]
Taking expectation under \(p^{\mathrm{pre}}\), and recalling the definitions
\[
A=\E_{p^{\mathrm{pre}}}\!\left[e^{r(X)/\alpha}\mathbf 1\{g(X)>0\}\right],
\qquad
B=\E_{p^{\mathrm{pre}}}\!\left[e^{r(X)/\alpha}\mathbf 1\{g(X)\le 0\}\right],
\]
we obtain
\[
\E_{p^{\mathrm{pre}}}\!\left[
\exp\!\left(\frac{r(X)+\lambda s(X)}{\alpha}\right)
\right]
=
A+e^{\lambda/\alpha}B.
\]
Hence
\begin{align}
\label{eq:G_explicit_form}
G(\lambda)=\alpha\log\bigl(A+e^{\lambda/\alpha}B\bigr)-\lambda(1-\beta).
\end{align}

Differentiate \eqref{eq:G_explicit_form}:
\[
G'(\lambda)
=
\alpha\cdot
\frac{\frac{1}{\alpha}e^{\lambda/\alpha}B}{A+e^{\lambda/\alpha}B}
-(1-\beta)
=
\frac{e^{\lambda/\alpha}B}{A+e^{\lambda/\alpha}B}
-(1-\beta).
\]
Differentiate once more:
\[
G''(\lambda)
=
\frac{1}{\alpha}\cdot
\frac{Ae^{\lambda/\alpha}B}{(A+e^{\lambda/\alpha}B)^2}
\ge 0.
\]
Thus \(G\) is convex on \([0,\infty)\). Therefore any minimizer is characterized by either the boundary case \(\lambda^*=0\), or the first-order condition \(G'(\lambda^*)=0\) when \(\lambda^*>0\).

First consider the boundary. Since
\[
G'(0)=\frac{B}{A+B}-(1-\beta),
\]
if \(G'(0)\ge 0\), then by convexity \(G\) is nondecreasing on \([0,\infty)\), and therefore the minimizer is
\[
\lambda^*=0.
\]

Now consider the case \(G'(0)<0\). Then the minimizer lies in the interior and satisfies
\[
G'(\lambda^*)=0.
\]
Thus
\[
\frac{e^{\lambda^*/\alpha}B}{A+e^{\lambda^*/\alpha}B}=1-\beta.
\]
Multiplying both sides by \(A+e^{\lambda^*/\alpha}B\), we get
\[
e^{\lambda^*/\alpha}B
=
(1-\beta)A+(1-\beta)e^{\lambda^*/\alpha}B.
\]
Rearranging,
\[
\beta e^{\lambda^*/\alpha}B=(1-\beta)A.
\]
Since \(B>0\), this yields
\[
e^{\lambda^*/\alpha}
=
\frac{(1-\beta)A}{\beta B},
\]
and therefore
\[
\lambda^*
=
\alpha\log\frac{(1-\beta)A}{\beta B}.
\]

Combining the boundary and interior cases, we conclude that
\[
\lambda^*
=
\alpha\left[\log\frac{(1-\beta)A}{\beta B}\right]_+.
\]

Since the primal problem is equivalent to \(\min_{\lambda\ge 0}G(\lambda)\), and the minimizing dual variable is \(\lambda^*\), the corresponding optimal primal distribution is the Gibbs optimizer \(P_{\lambda^*}^*\) from \eqref{eq:lambda_optimizer_density}. That is,
\[
\frac{dp^*}{dp^{\mathrm{pre}}}(x)
=
\frac{
\exp\!\left(\frac{r(x)+\lambda^* s(x)}{\alpha}\right)
}{
\E_{p^{\mathrm{pre}}}\!\left[
\exp\!\left(\frac{r(X)+\lambda^* s(X)}{\alpha}\right)
\right]
}.
\]
Equivalently,
\[
p^*(x)\propto p^{\mathrm{pre}}(x)\exp\!\left(\frac{r(x)+\lambda^* s(x)}{\alpha}\right).
\]
This completes the proof.

\subsection{Proof of Proposition~\ref{prop:ccfo-mixture}}
\label{app:ccfo-mixture-proof}

Since $s$ is zero on $F^c$ and one on $F$, for every $\lambda\geq0$,
\[
\int \exp\!\left(\frac{r(x)+\lambda s(x)}{\alpha}\right)
\,dp^{\mathrm{pre}}(x)
=A+e^{\lambda/\alpha}B.
\]
This normalizing constant is positive and finite.
Dividing the density of $p_\lambda$ by that of $\mu$ gives
\begin{equation}
\frac{dp_\lambda}{d\mu}(x)
=\frac{e^{\lambda s(x)/\alpha}}
 {1-h+e^{\lambda/\alpha}h}.
\label{eq:app-ccfo-density-mu}
\end{equation}
Both conditional measures are well-defined because $0<h<1$:
for $E\in\mathcal F$,
\[
\mu(E\mid F)=\frac{\mu(E\cap F)}{h},
\qquad
\mu(E\mid F^c)=\frac{\mu(E\cap F^c)}{1-h}.
\]
Integrating \eqref{eq:app-ccfo-density-mu} over $E$ therefore yields
\begin{align*}
p_\lambda(E)
&=\frac{\mu(E\cap F^c)
 +e^{\lambda/\alpha}\mu(E\cap F)}
 {1-h+e^{\lambda/\alpha}h}\\
&=\frac{1-h}{1-h+e^{\lambda/\alpha}h}\,
 \mu(E\mid F^c)
 +\frac{e^{\lambda/\alpha}h}
 {1-h+e^{\lambda/\alpha}h}\,
 \mu(E\mid F).
\end{align*}
The second coefficient is $h_\lambda$, and the first is
$1-h_\lambda$. Since the equality holds for every measurable $E$,
it proves the mixture identity. Setting $E=F$ also shows that
$p_\lambda(F)=h_\lambda$.

It remains to compute the feasible mass at $\lambda^\star$.
Recall that
\[
\lambda^\star=\alpha\left[
\log\frac{(1-\beta)A}{\beta B}\right]_+.
\]
If $h\geq1-\beta$, then
\[
\frac{B}{A+B}\geq1-\beta
\quad\Longleftrightarrow\quad
\beta B\geq(1-\beta)A.
\]
Thus, the logarithm is nonpositive, $\lambda^\star=0$, and
$p_{\lambda^\star}(F)=h$.
If $h<1-\beta$, the inequalities reverse, so $\lambda^\star>0$
and
\[
e^{\lambda^\star/\alpha}
=\frac{(1-\beta)A}{\beta B}.
\]
Substituting this identity into the feasible mass gives
\[
p_{\lambda^\star}(F)
=\frac{e^{\lambda^\star/\alpha}B}
 {A+e^{\lambda^\star/\alpha}B}
=\frac{(1-\beta)A/\beta}
 {A+(1-\beta)A/\beta}
=1-\beta.
\]
These two cases establish
$p^\star(F)=\max\{h,1-\beta\}$. The proof is complete.

\subsection{Proof of Proposition~\ref{prop:ccfo-sensitivity}}

Before the proof of Proposition~\ref{prop:ccfo-sensitivity}, we provide a useful lemma.

\begin{lemma}[Multiplier stability]
\label{lemma:sensitivity_lambda}
For any $\lambda_1,\lambda_2\geq0$,
\begin{equation}
\|p_{\lambda_1}-p_{\lambda_2}\|_{\mathrm{TV}}
=|h_{\lambda_1}-h_{\lambda_2}|
\leq\frac{|\lambda_1-\lambda_2|}{4\alpha}.
\label{eq:ccfo-multiplier-stability}
\end{equation}
\end{lemma}

\textit{Proof:}
Subtracting the two mixture representations in
Proposition~\ref{prop:ccfo-mixture}, we obtain, for every
$E\in\mathcal F$,
\[
p_{\lambda_1}(E)-p_{\lambda_2}(E)
=(h_{\lambda_1}-h_{\lambda_2})
\bigl(\mu(E\mid F)-\mu(E\mid F^c)\bigr).
\]
The absolute value of the difference of the two conditional
probabilities is at most one for every $E$.
For $E=F$, it is exactly one, since
$\mu(F\mid F)=1$ and $\mu(F\mid F^c)=0$.
Taking the supremum over measurable $E$ thus gives the exact identity
\[
\|p_{\lambda_1}-p_{\lambda_2}\|_{\mathrm{TV}}
=|h_{\lambda_1}-h_{\lambda_2}|.
\]

Next, differentiating the explicit expression for $h_\lambda$ gives
\begin{align*}
\frac{d h_\lambda}{d\lambda}
&=\frac{\alpha^{-1}e^{\lambda/\alpha}h
 (1-h+e^{\lambda/\alpha}h)
 -\alpha^{-1}e^{2\lambda/\alpha}h^2}
 {(1-h+e^{\lambda/\alpha}h)^2}\\
&=\frac{e^{\lambda/\alpha}h(1-h)}
 {\alpha(1-h+e^{\lambda/\alpha}h)^2}
=\frac{h_\lambda(1-h_\lambda)}{\alpha}.
\end{align*}
Because
$h_\lambda(1-h_\lambda)
=\frac14-(h_\lambda-\frac12)^2\leq\frac14$,
we have $0\leq d h_\lambda/d\lambda\leq1/(4\alpha)$.
Integrating this derivative between
$\min\{\lambda_1,\lambda_2\}$ and
$\max\{\lambda_1,\lambda_2\}$ yields
\[
|h_{\lambda_1}-h_{\lambda_2}|
\leq\frac{|\lambda_1-\lambda_2|}{4\alpha}.
\]
Combining the last two displays proves the lemma. The proof is complete. \qed

Now we are ready to prove Proposition~\ref{prop:ccfo-sensitivity}.
The first inequality follows directly from Lemma~\ref{lemma:sensitivity_lambda} with
$\lambda_1=\widehat\lambda$ and $\lambda_2=\lambda^\star$.
For the second inequality, define
\[
u=\log\frac{(1-\beta)A}{\beta B},
\qquad
\widehat u=\log\frac{(1-\beta)\widehat A}{\beta\widehat B}.
\]
These quantities are finite because all four masses are positive.
The map $z\mapsto[z]_+$ is $1$-Lipschitz. Indeed, if both
arguments are nonnegative, its difference equals their difference;
if both are nonpositive, its difference is zero. If one argument is
nonnegative and the other nonpositive, for example $a\geq0\geq b$,
then $|[a]_+-[b]_+|=a\leq a-b=|a-b|$.
It follows that
\begin{align*}
|\widehat\lambda-\lambda^\star|
&=\alpha|[\widehat u]_+-[u]_+|\\
&\leq\alpha|\widehat u-u|\\
&=\alpha\left|
 (\log\widehat A-\log A)
 -(\log\widehat B-\log B)\right|\\
&=\alpha\left|
 \log\frac{\widehat A}{A}-\log\frac{\widehat B}{B}
 \right|.
\end{align*}
Combining this estimate with Lemma~\ref{lemma:sensitivity_lambda} completes the proof.

\subsection{Finite-sample analysis of the estimated multiplier}
\label{app:ccfo-finite-sample}

We quantify the sampling error in the log ratio appearing in
Proposition~\ref{prop:ccfo-sensitivity}. Let
$x_1,\ldots,x_N\overset{\mathrm{i.i.d.}}{\sim}p^{\mathrm{pre}}$,
and let $\widehat A,\widehat B$ be the empirical means in
\eqref{eq:ccfo-empirical-masses}. 
The weighted observations defining $\widehat A$ and $\widehat B$
are nonnegative and integrable, with expectations $A$ and $B$,
respectively. When these estimates are formed from the first $N$
observations of an infinite i.i.d. sequence, the strong law of large
numbers yields
\[
\widehat A\longrightarrow A,
\qquad
\widehat B\longrightarrow B
\qquad\text{almost surely as }N\to\infty.
\]
Since $A,B>0$, both empirical masses are positive for all sufficiently
large $N$, almost surely. Continuity of the logarithm therefore gives
\[
\left|
\log\frac{\widehat A}{A}-\log\frac{\widehat B}{B}
\right|\longrightarrow0
\qquad\text{almost surely}.
\]
The definition of $\widehat\lambda$ and continuity of the positive-part
map imply $\widehat\lambda\to\lambda^\star$ almost surely.
Proposition~\ref{prop:ccfo-sensitivity} further gives
$\|p_{\widehat\lambda}-p_{\lambda^\star}\|_{\mathrm{TV}}\to0$
almost surely. These conclusions require only integrability; the
following high-probability rate uses an additional boundedness
assumption.

\begin{proposition}
\label{prop:ccfo-finite-sample-appendix}
Assume that $e^{r(X)/\alpha}\leq M$ almost surely under
$p^{\mathrm{pre}}$ for some $M\in(0,\infty)$. For
$\delta\in(0,1)$, define
\begin{equation}
\rho_N=
\sqrt{\frac{3M\log(4/\delta)}{N\min\{A,B\}}}.
\label{eq:app-ccfo-rho}
\end{equation}
If $\rho_N<1$, then, with probability at least $1-\delta$,
$\widehat A,\widehat B>0$ and
\begin{equation}
\left|
\log\frac{\widehat A}{A}-\log\frac{\widehat B}{B}
\right|
\leq\log\frac{1+\rho_N}{1-\rho_N}.
\label{eq:app-ccfo-log-error}
\end{equation}
On the same event, the multiplier $\widehat\lambda
=\alpha\left[
\log\frac{(1-\beta)\widehat A}{\beta\widehat B}
\right]_+$ is well-defined and satisfies
\begin{equation}
\|p_{\widehat\lambda}-p_{\lambda^\star}\|_{\mathrm{TV}}
\leq\frac14\log\frac{1+\rho_N}{1-\rho_N}.
\label{eq:app-ccfo-sharp-sampling}
\end{equation}
In particular, if
\begin{equation}
N\geq\frac{12M}{\min\{A,B\}}\log\frac4\delta,
\label{eq:app-ccfo-sample-size-condition}
\end{equation}
then, with probability at least $1-\delta$,
\begin{equation}
\left|
\log\frac{\widehat A}{A}-\log\frac{\widehat B}{B}
\right|\leq4\rho_N,
\qquad
\|p_{\widehat\lambda}-p_{\lambda^\star}\|_{\mathrm{TV}}
\leq\rho_N.
\label{eq:app-ccfo-square-root-rate}
\end{equation}
\end{proposition}

\begin{proof}
Define the weighted observations
\[
Y_i^A=e^{r(x_i)/\alpha}(1-s(x_i)),
\qquad
Y_i^B=e^{r(x_i)/\alpha}s(x_i).
\]
Each sequence is i.i.d. across $i$, and
\[
0\leq Y_i^A,Y_i^B\leq M,
\qquad
\mathbb E[Y_i^A]=A,
\qquad
\mathbb E[Y_i^B]=B.
\]
Also, $\widehat A=N^{-1}\sum_iY_i^A$ and
$\widehat B=N^{-1}\sum_iY_i^B$.

For independent random variables $Y_1,\ldots,Y_N\in[0,M]$
with common mean $m>0$, the multiplicative Chernoff--Hoeffding
bound, applied to $Y_i/M$, gives, for every $\rho\in(0,1)$,
\begin{equation}
\Pr\!\left(
\left|\frac{N^{-1}\sum_{i=1}^NY_i}{m}-1\right|>\rho
\right)
\leq2\exp\!\left(-\frac{Nm\rho^2}{3M}\right);
\label{eq:app-ccfo-relative-concentration}
\end{equation}
see \citet[Chapter~1]{dubhashi2009concentration}.
Applying \eqref{eq:app-ccfo-relative-concentration} separately to
$Y_i^A$ and $Y_i^B$, followed by a union bound, yields
\begin{align*}
&\Pr\!\left(
\left|\frac{\widehat A}{A}-1\right|>\rho
\ \text{or}\
\left|\frac{\widehat B}{B}-1\right|>\rho
\right)\\
&\qquad\leq
2\exp\!\left(-\frac{NA\rho^2}{3M}\right)
+2\exp\!\left(-\frac{NB\rho^2}{3M}\right)\\
&\qquad\leq
4\exp\!\left(-\frac{N\min\{A,B\}\rho^2}{3M}\right).
\end{align*}
Although $\widehat A$ and $\widehat B$ use the same samples,
independence between the two estimates is not required for this
union bound. Substituting $\rho=\rho_N<1$ makes the final expression
equal to $\delta$. Consequently, with probability at least
$1-\delta$,
\begin{equation}
1-\rho_N\leq\frac{\widehat A}{A}\leq1+\rho_N,
\qquad
1-\rho_N\leq\frac{\widehat B}{B}\leq1+\rho_N.
\label{eq:app-ccfo-relative-errors}
\end{equation}

On this event, $1-\rho_N>0$ implies
$\widehat A,\widehat B>0$. Dividing the bounds in
\eqref{eq:app-ccfo-relative-errors} gives
\[
\frac{1-\rho_N}{1+\rho_N}
\leq
\frac{\widehat A/A}{\widehat B/B}
\leq
\frac{1+\rho_N}{1-\rho_N}.
\]
Taking logarithms, using their monotonicity on $(0,\infty)$,
we obtain
\[
-\log\frac{1+\rho_N}{1-\rho_N}
\leq
\log\frac{\widehat A}{A}-\log\frac{\widehat B}{B}
\leq
\log\frac{1+\rho_N}{1-\rho_N}.
\]
This proves \eqref{eq:app-ccfo-log-error}.
Applying Proposition~\ref{prop:ccfo-sensitivity} on the same event gives
\eqref{eq:app-ccfo-sharp-sampling}.

Finally, \eqref{eq:app-ccfo-sample-size-condition} implies
$\rho_N\leq1/2$. For $0\leq\rho\leq1/2$,
\[
\log\frac{1+\rho}{1-\rho}
=\int_{1-\rho}^{1+\rho}\frac{dt}{t}
\leq\frac{2\rho}{1-\rho}
\leq4\rho.
\]
Substituting $\rho=\rho_N$ into
\eqref{eq:app-ccfo-log-error} and
\eqref{eq:app-ccfo-sharp-sampling} proves
\eqref{eq:app-ccfo-square-root-rate}.
\end{proof}

For fixed problem parameters and confidence level $\delta$, both
the empirical log-ratio error and the resulting total-variation
error admit $O(N^{-1/2})$ bounds. The constant depends on
$M/\min\{A,B\}$, so the bound can require a large calibration
sample when either region has little reward-weighted mass relative
to the maximum weight. 

The same event also controls the feasibility shortfall. Under
\eqref{eq:app-ccfo-sample-size-condition},
Proposition~\ref{prop:ccfo-mixture} and the definition of total
variation give
\[
p_{\widehat\lambda}(F)
\geq p_{\lambda^\star}(F)
-\|p_{\widehat\lambda}-p_{\lambda^\star}\|_{\mathrm{TV}}
\geq1-\beta-\rho_N.
\]
These statements concern the ideal target $p_{\widehat\lambda}$
and do not include approximation error from the fine-tuning solver.

\subsection{Proof of Proposition~\ref{prop:g_oracle_sensitivity}}
\label{app:ccfo-oracle-proof}

Let $\hat g$ be measurable, so that
$\hat s=\mathbf{1}\{\hat g\leq0\}$ is a measurable binary function.
Fix $\lambda\geq0$ and define, only within this proof,
\[
c=e^{\lambda/\alpha}-1,
\qquad
a(x)=1+c\,s(x),
\qquad
\widehat a(x)=1+c\,\hat s(x).
\]
Since $s,\hat s\in\{0,1\}$, we have
\[
a(x)=e^{\lambda s(x)/\alpha},
\qquad
\widehat a(x)=e^{\lambda\hat s(x)/\alpha}.
\]
Both functions take values in $[1,e^{\lambda/\alpha}]$.
Their normalizing constants $Z=\int a\,d\mu,
,
\widehat Z=\int\widehat a\,d\mu$
therefore satisfy $1\leq Z,\widehat Z\leq e^{\lambda/\alpha}$,
and
\[
\frac{dp_\lambda}{d\mu}=\frac{a}{Z},
\qquad
\frac{d\widehat p_\lambda}{d\mu}
=\frac{\widehat a}{\widehat Z}.
\]
Moreover,
\begin{equation}
\int|\widehat a-a|\,d\mu
=c\int|\hat s-s|\,d\mu=c\delta_g,
\qquad
|\widehat Z-Z|
\leq\int|\widehat a-a|\,d\mu=c\delta_g.
\label{eq:app-ccfo-oracle-unnormalized}
\end{equation}

We next recall why total variation equals half the $L^1$ distance
between probability densities. If $f$ and $\hat f$ are densities
with respect to $\mu$, then $H=\hat f-f$ satisfies $\int H\,d\mu=0$.
Its positive and negative parts therefore have equal integrals:
$\int H_+\,d\mu=\int H_-\,d\mu=\tfrac12\int|H|\,d\mu$.
For every measurable $E$, $\int_E H\,d\mu$ lies between
$-\int H_-\,d\mu$ and $\int H_+\,d\mu$; the upper endpoint is
attained at $E=\{H\geq0\}$.
Taking the supremum of the absolute value proves
\[
\sup_E\left|\int_E(\hat f-f)\,d\mu\right|
=\frac12\int|\hat f-f|\,d\mu.
\]
Applying this identity to the two densities above, and using
\[
\frac{\widehat a}{\widehat Z}-\frac{a}{Z}
=\frac{\widehat a-a}{\widehat Z}
+a\left(\frac1{\widehat Z}-\frac1Z\right),
\]
we obtain
\begin{align*}
2\|\widehat p_\lambda-p_\lambda\|_{\mathrm{TV}}
&=\int\left|
 \frac{\widehat a}{\widehat Z}-\frac{a}{Z}
 \right|\,d\mu\\
&\leq
\frac{1}{\widehat Z}\int|\widehat a-a|\,d\mu
+\left|\frac1{\widehat Z}-\frac1Z\right|\int a\,d\mu\\
&=\frac{\int|\widehat a-a|\,d\mu+|Z-\widehat Z|}
 {\widehat Z}\\
&\leq\frac{2c\delta_g}{\widehat Z}
\leq2c\delta_g.
\end{align*}
The penultimate inequality uses
\eqref{eq:app-ccfo-oracle-unnormalized}; the last uses
$\widehat Z\geq1$.
Dividing by two and substituting
$c=e^{\lambda/\alpha}-1$ proves $\|\widehat p_\lambda-p_\lambda\|_{\mathrm{TV}}
\leq\bigl(e^{\lambda/\alpha}-1\bigr)\delta_g.$

Finally, $F$ is measurable, so the definition of total variation gives
\[
|\widehat p_\lambda(F)-p_\lambda(F)|
\leq\|\widehat p_\lambda-p_\lambda\|_{\mathrm{TV}}.
\]
Combining the two inequalities proves $|\widehat p_\lambda(F)-p_\lambda(F)|
\leq\bigl(e^{\lambda/\alpha}-1\bigr)\delta_g.$ The proof is complete.

\clearpage
\newpage

\section{Relation to gated reward fine-tuning}\label{sec:ccfo-gated}

A simple heuristic for encouraging constraint satisfaction is the so-called
\emph{gated-reward fine-tuning}, which replaces $r(x)$ with
$r(x)s(x)$ and thus assigns zero reward to infeasible samples. We compare this approach with CCFO at the level of their ideal
target distributions, using the same reference distribution
$p^{\mathrm{pre}}$, reward $r$, feasibility indicator $s$, and
KL regularization coefficient $\alpha$.
It can be shown that the gated-reward target is
\begin{equation}
\frac{dp^{\mathrm{gate}}}{dp^{\mathrm{pre}}}(x)
=\frac{\exp\!\left(r(x)s(x)/\alpha\right)}
 {B+p^{\mathrm{pre}}(F^c)}.
\label{eq:ccfo-gated-target}
\end{equation}
The following proposition characterizes its relationship with the
CCFO target family $p_\lambda$.

\begin{proposition}
\label{prop:ccfo-gated}
Assume $0<A,B<\infty$. For $\lambda\geq0$, CCFO and gated-reward fine-tuning satisfy
\begin{equation}
p_\lambda(\cdot\mid F)
=p^{\mathrm{gate}}(\cdot\mid F)
=\mu(\cdot\mid F).
\label{eq:ccfo-gated-feasible}
\end{equation}
On the infeasible region,
\begin{equation}
p_\lambda(\cdot\mid F^c)=\mu(\cdot\mid F^c),
\qquad
p^{\mathrm{gate}}(\cdot\mid F^c)
=p^{\mathrm{pre}}(\cdot\mid F^c).
\label{eq:ccfo-gated-infeasible}
\end{equation}
Their feasibility probabilities are $p_\lambda(F)=\frac{e^{\lambda/\alpha}B}
 {A+e^{\lambda/\alpha}B}$ and $p^{\mathrm{gate}}(F)=\frac{B}{B+p^{\mathrm{pre}}(F^c)}$, respectively.
\end{proposition}

Proposition~\ref{prop:ccfo-gated} shows that CCFO and gated-reward
fine-tuning share the same conditional distribution of feasible
samples. Their ideal targets therefore differ in two respects:
the probability mass assigned to the feasible set and the
reward-based preferences retained within the infeasible region.

\paragraph{Explicit control of feasibility.}
CCFO selects $\lambda^\star$ to ensure $p_{\lambda^\star}(F)=\max\{h,1-\beta\}$, where $h=\mu(F)$. In contrast, the feasibility probability of the uncalibrated gated target is determined implicitly by $r$, $p^{\mathrm{pre}}$, $F$, and $\alpha$, and need not satisfy a prescribed requirement. CCFO thus provides explicit control over how frequently feasible samples are generated without changing their conditional distribution.

\paragraph{Preserving the original preference within infeasible region.}
Within $F^c$, CCFO retains the reward-tilted conditional distribution $\mu(\cdot\mid F^c)$, whereas gating preserves $p^{\mathrm{pre}}(\cdot\mid F^c)$ and removes reward-based preferences among infeasible samples.
At matched feasibility, the CCFO target achieves both an
expected original reward and a KL-regularized original objective at least as large as those of the gated target; see Proposition~\ref{prop:ccfo-gated-matched} for more details.
Since their feasible conditional distributions coincide, the improvement arises entirely from the treatment of infeasible samples.

Preserving the original reward is meaningful when the constraint oracle is imperfect. For example, in a scientific discovery task with an inaccurate feasibility oracle, a high-reward candidate classified as infeasible may still warrant further evaluation. CCFO retains reward-based preferences among such candidates, whereas gated reward fine-tuning assigns them all zero reward.
Conversely, when infeasible samples have no downstream utility,
the gated reward $rs$ may better represent the intended objective. This choice is compatible with explicit feasibility control: applying CCFO with $rs$ as the base reward yields the pseudo-reward $(r+\lambda)s$, with $\lambda$ calibrated for this gated objective to meet the prescribed feasibility requirement.

\paragraph{Comparison at matched feasibility.}

The next result quantifies the difference for the original, ungated
utility. It includes the unshifted gated baseline by setting $c=0$,
and also covers the matched shifted gate in
\eqref{eq:app-ccfo-gated-matching-shift}.

\begin{proposition}[Original utility at matched feasibility]
\label{prop:ccfo-gated-matched}
In addition to the standing assumptions, suppose
$\mathbb E_\mu[|r(X)|]<\infty$ and
$\mathbb E_{p^{\mathrm{pre}}}[|r(X)|]<\infty$.
Let $\lambda\geq0$ and $c\in\mathbb R$ be finite and satisfy
$p_\lambda(F)=p^{\mathrm{gate}}_c(F)=q\in(0,1)$.
Define, for this comparison,
\[
J(p)=\mathbb E_p[r(X)]
-\alpha D_{\mathrm{KL}}(p\|p^{\mathrm{pre}}).
\]
Then
\begin{equation}
\begin{aligned}
J(p_\lambda)-J(p^{\mathrm{gate}}_c)
&=\alpha(1-q)D_{\mathrm{KL}}\!\left(
 p^{\mathrm{pre}}(\cdot\mid F^c)
 \|\mu(\cdot\mid F^c)\right)\\
&\geq0.
\end{aligned}
\label{eq:app-ccfo-gated-objective-gap}
\end{equation}
Moreover,
\begin{equation}
\begin{aligned}
&\mathbb E_{p_\lambda}[r(X)]
-\mathbb E_{p^{\mathrm{gate}}_c}[r(X)]\\
&\quad=\alpha(1-q)\Bigl[
D_{\mathrm{KL}}\!\left(
 \mu(\cdot\mid F^c)\|p^{\mathrm{pre}}(\cdot\mid F^c)\right)\\
&\qquad\qquad+ D_{\mathrm{KL}}\!\left(
 p^{\mathrm{pre}}(\cdot\mid F^c)\|\mu(\cdot\mid F^c)\right)
\Bigr]\geq0.
\end{aligned}
\label{eq:app-ccfo-gated-reward-gap}
\end{equation}
Both gaps vanish if and only if $r$ is constant
$p^{\mathrm{pre}}(\cdot\mid F^c)$-almost surely.
\end{proposition}

\paragraph{Additive reward shifts and calibration of a gated target.}

For a constant $c\in\mathbb R$, replace $r$ by $r+c$.
The corresponding CCFO masses are
\[
A_c=e^{c/\alpha}A,
\qquad B_c=e^{c/\alpha}B.
\]
The multiplier is unchanged because
\[
\alpha\left[\log\frac{(1-\beta)A_c}{\beta B_c}\right]_+
=\alpha\left[\log\frac{(1-\beta)A}{\beta B}\right]_+
=\lambda^\star.
\]
For any fixed finite $\lambda\geq0$, the common factor
$e^{c/\alpha}$ also cancels from the target density:
\[
\frac{e^{(r(x)+c+\lambda s(x))/\alpha}}
 {A_c+e^{\lambda/\alpha}B_c}
=\frac{e^{(r(x)+\lambda s(x))/\alpha}}
 {A+e^{\lambda/\alpha}B}.
\]
Hence both the multiplier and the target distribution are invariant
to the shift. The same cancellation applies to the empirical
multiplier when the same calibration samples are used and both
empirical masses are positive.

For gated-reward fine-tuning, the shifted target instead satisfies
\[
\frac{dp^{\mathrm{gate}}_c}{dp^{\mathrm{pre}}}(x)
=\frac{e^{(r(x)+c)s(x)/\alpha}}
 {p^{\mathrm{pre}}(F^c)+e^{c/\alpha}B}.
\]
The conditional distributions remain unchanged:
\[
p^{\mathrm{gate}}_c(\cdot\mid F)=\mu(\cdot\mid F),
\qquad
p^{\mathrm{gate}}_c(\cdot\mid F^c)
=p^{\mathrm{pre}}(\cdot\mid F^c).
\]
The feasible odds are
\[
\frac{p^{\mathrm{gate}}_c(F)}{1-p^{\mathrm{gate}}_c(F)}
=\frac{e^{c/\alpha}B}{p^{\mathrm{pre}}(F^c)}.
\]
They are strictly increasing in $c$ and range from zero to infinity.
For any desired probability $q\in(0,1)$, the unique offset attaining
$p^{\mathrm{gate}}_c(F)=q$ is consequently
\begin{equation}
c=\alpha\log\frac{q\,p^{\mathrm{pre}}(F^c)}{(1-q)B}.
\label{eq:app-ccfo-gated-calibration}
\end{equation}
In particular, to match the feasibility of a given $p_\lambda$, use
\begin{equation}
c=\lambda-\alpha\log\frac{A}{p^{\mathrm{pre}}(F^c)}.
\label{eq:app-ccfo-gated-matching-shift}
\end{equation}
This follows by substituting
$q/(1-q)=e^{\lambda/\alpha}B/A$
into \eqref{eq:app-ccfo-gated-calibration}. Thus, gating itself does
not prevent probability calibration; an uncalibrated gated reward
simply fixes this offset at zero.

\subsection{Proof of Proposition~\ref{prop:ccfo-gated}.}

Since $s$ is binary,
\[
e^{r(x)s(x)/\alpha}
=e^{r(x)/\alpha}s(x)+(1-s(x)).
\]
Its integral under $p^{\mathrm{pre}}$ is therefore
$B+p^{\mathrm{pre}}(F^c)$, which is finite and strictly positive.
The exponential-tilt characterization of KL-regularized fine-tuning
gives \eqref{eq:ccfo-gated-target}.
Integrating this density over $F$ gives
\[
p^{\mathrm{gate}}(F)=\frac{B}{B+p^{\mathrm{pre}}(F^c)}.
\]
For any measurable set $E$, conditioning on $F$ then yields
\begin{align*}
p^{\mathrm{gate}}(E\mid F)
&=\frac{p^{\mathrm{gate}}(E\cap F)}
 {p^{\mathrm{gate}}(F)}\\
&=\frac{\int_{E\cap F} e^{r(x)/\alpha}
 \,dp^{\mathrm{pre}}(x)}{B}
=\mu(E\mid F).
\end{align*}
Similarly, the density of $p_\lambda$ gives
\[
p_\lambda(F)=\frac{e^{\lambda/\alpha}B}
 {A+e^{\lambda/\alpha}B}.
\]
Since $\lambda$ is finite, this probability lies strictly between
zero and one, and
\begin{align*}
p_\lambda(E\mid F)
&=\frac{e^{\lambda/\alpha}
 \int_{E\cap F} e^{r(x)/\alpha}\,dp^{\mathrm{pre}}(x)}
 {e^{\lambda/\alpha}B}\\
&=\frac{\int_{E\cap F} e^{r(x)/\alpha}
 \,dp^{\mathrm{pre}}(x)}{B}
=\mu(E\mid F).
\end{align*}
These identities prove \eqref{eq:ccfo-gated-feasible}.

On $F^c$, the gated exponential weight equals one, whereas the
CCFO weight equals $e^{r(x)/\alpha}$. Thus,
\[
p^{\mathrm{gate}}(E\mid F^c)
=\frac{p^{\mathrm{pre}}(E\cap F^c)}{p^{\mathrm{pre}}(F^c)},
\qquad
p_\lambda(E\mid F^c)
=\frac{\int_{E\cap F^c}e^{r(x)/\alpha}
 \,dp^{\mathrm{pre}}(x)}{A}.
\]
The right-hand sides are
$p^{\mathrm{pre}}(E\mid F^c)$ and $\mu(E\mid F^c)$,
respectively. This proves \eqref{eq:ccfo-gated-infeasible}.
The two feasibility probabilities were established above,
completing the proof.

\subsection{Proof of Proposition~\ref{prop:ccfo-gated-matched}}

For the duration of the proof, write
\[
Q=\mu(\cdot\mid F),\qquad
P=\mu(\cdot\mid F^c),\qquad
P_0=p^{\mathrm{pre}}(\cdot\mid F^c).
\]
The conditional-distribution identities and the matching masses give
\[
p_\lambda=qQ+(1-q)P,
\qquad
p^{\mathrm{gate}}_c=qQ+(1-q)P_0.
\]
The integrability assumptions imply finite absolute reward
expectations under $Q,P,P_0$ and hence under both mixtures.
The logarithms of the target densities relative to
$p^{\mathrm{pre}}$ are affine functions of $r$ on each of $F,F^c$,
with finite constants. Their absolute expectations are therefore
finite as well, so the objective values used below are well-defined.

Set $K=A/p^{\mathrm{pre}}(F^c)\in(0,\infty)$.
On the infeasible region, the conditional density ratio is
\[
\frac{dP}{dP_0}(x)=\frac{e^{r(x)/\alpha}}{K}.
\]
This ratio is strictly positive and finite almost surely, since
$r$ is real-valued. The conditional measures are thus mutually
absolutely continuous. Taking its logarithm and integrating under
$P$ and $P_0$, respectively, gives
\begin{align}
D_{\mathrm{KL}}(P\|P_0)
&=\frac{\mathbb E_P[r(X)]}{\alpha}-\log K,
\label{eq:app-ccfo-forward-conditional-kl}\\
D_{\mathrm{KL}}(P_0\|P)
&=\log K-\frac{\mathbb E_{P_0}[r(X)]}{\alpha}.
\label{eq:app-ccfo-reverse-conditional-kl}
\end{align}
All terms are finite by the moment assumptions. Adding these
identities yields
\[
\mathbb E_P[r(X)]-\mathbb E_{P_0}[r(X)]
=\alpha\bigl(D_{\mathrm{KL}}(P\|P_0)
 +D_{\mathrm{KL}}(P_0\|P)\bigr).
\]
The common feasible component of the two mixtures cancels, so
\[
\mathbb E_{p_\lambda}[r(X)]
-\mathbb E_{p^{\mathrm{gate}}_c}[r(X)]
=(1-q)\bigl(\mathbb E_P[r(X)]
-\mathbb E_{P_0}[r(X)]\bigr).
\]
Substitution proves \eqref{eq:app-ccfo-gated-reward-gap}.

To compare the regularized objectives, let
$Z_\lambda=A+e^{\lambda/\alpha}B$.
The target density satisfies
\[
\log\frac{dp_\lambda}{dp^{\mathrm{pre}}}(x)
=\frac{r(x)+\lambda s(x)}{\alpha}-\log Z_\lambda.
\]
Using this identity to expand
$D_{\mathrm{KL}}(p^{\mathrm{gate}}_c\|p_\lambda)$ gives
\begin{align*}
D_{\mathrm{KL}}(p^{\mathrm{gate}}_c\|p_\lambda)
&=D_{\mathrm{KL}}(p^{\mathrm{gate}}_c\|p^{\mathrm{pre}})\\
&\quad-\frac{\mathbb E_{p^{\mathrm{gate}}_c}[r(X)]
+\lambda q}{\alpha}
+\log Z_\lambda.
\end{align*}
Rearranging,
\[
J(p^{\mathrm{gate}}_c)
=\alpha\log Z_\lambda-\lambda q
-\alpha D_{\mathrm{KL}}(p^{\mathrm{gate}}_c\|p_\lambda).
\]
Integrating the same log-density identity under $p_\lambda$ gives
$J(p_\lambda)=\alpha\log Z_\lambda-\lambda q$.
Consequently,
\[
J(p_\lambda)-J(p^{\mathrm{gate}}_c)
=\alpha D_{\mathrm{KL}}(p^{\mathrm{gate}}_c\|p_\lambda).
\]
Because the two distributions have identical restrictions to $F$
and equal mass on $F^c$, their density ratio is one on $F$ and
$dP_0/dP$ on $F^c$. Integration over the two regions therefore yields
\[
D_{\mathrm{KL}}(p^{\mathrm{gate}}_c\|p_\lambda)
=(1-q)D_{\mathrm{KL}}(P_0\|P).
\]
This proves \eqref{eq:app-ccfo-gated-objective-gap}.
Nonnegativity follows from nonnegativity of KL divergence.
Finally, because $q<1$, either gap can be zero only when $P=P_0$.
The conditional density formula shows that this equality holds
if and only if $e^{r/\alpha}=K$ $P_0$-almost surely, equivalently
$r=\alpha\log K$ $P_0$-almost surely. This proves the equality
characterization.

\clearpage
\newpage
\section{Experimental results}\label{sec:experimental_details}

\subsection{2D examples}

\subsubsection{Implementation}
\label{app:2d-implementation}

\paragraph{Distribution and optimization.}
We discretize $[-4,6]\times[-4,4]$ using a uniform $161\times129$ grid $\mathcal{G}$ with spacing $0.0625$ along both coordinates. Each method produces a categorical distribution over the resulting $20769$ grid points. The reference distribution is obtained by evaluating an isotropic Gaussian mixture on the grid and renormalizing:
\begin{equation}
    p_{\mathrm{pre}}(x_i)
    \propto \sum_{k=1}^{4} w_k
    \mathcal{N}(x_i;\mu_k,\sigma_k^2 I_2),
    \qquad x_i\in\mathcal{G}.
    \label{eq:2d-prior}
\end{equation}

The mixture parameters are listed in Table~\ref{tab:2d-priors}. We optimize the distribution directly on this finite support, without neural approximation, so that these examples isolate the effect of the constraint formulation. All optimized distributions maximize
\begin{equation}
    J(q)=\mathbb{E}_{X\sim q}[r(X)]
    -\alpha D_{\mathrm{KL}}(q\Vert p_{\mathrm{pre}}),
    \qquad \alpha=0.7.
    \label{eq:2d-objective}
\end{equation}
Let $\mathcal{F}=\{x\in\mathcal{G}:g(x)\leq0\}$. CFO imposes $\mathbb{E}_{q}[g(X)]\leq c$, whereas CCFO imposes $q(\mathcal{F})\geq1-\beta$. The visual comparisons use $c=0$ and
$\beta\in\{0.1,0\}$.

\begin{table}[H]
    \centering
    \caption{Parameters of the pre-trained Gaussian mixtures.
    Each component has covariance $\sigma_k^2I_2$.}
    \label{tab:2d-priors}
    \begin{tabular}{llrr}
        \toprule
        Example & $\mu_k$ & $\sigma_k$ & $w_k$ \\
        \midrule
        Triangles & $(-2.3,-0.5)$ & 0.75 & 0.24 \\
                  & $(1.4,0.1)$   & 0.78 & 0.24 \\
                  & $(2.5,0.35)$  & 0.60 & 0.24 \\
                  & $(0,0)$       & 1.10 & 0.28 \\
        \midrule
        Striped Tunnel & $(-0.8,0)$   & 0.80 & 0.28 \\
                       & $(1.0,0)$    & 0.70 & 0.30 \\
                       & $(2.2,0.2)$  & 0.65 & 0.24 \\
                       & $(3.2,-0.1)$ & 0.65 & 0.18 \\
        \bottomrule
    \end{tabular}
\end{table}

\paragraph{Triangles.}
For a triangle $T$, define $h_T(x)=\max_{j=1,2,3} n_j^\top(x-v_j)$, where $v_j$ lies on its $j$th edge and $n_j$ is the corresponding outward unit normal. Thus, $h_T(x)\leq0$ exactly inside or on the boundary of $T$.
The two triangles have vertices
\begin{align*}
    T_1 &: \quad (-3.2,-2.2),\;(-1.2,-2.0),\;(-2.4,1.2),\\
    T_2 &: \quad (0.3,-2.2),\;(3.7,0.15),\;(1.0,2.2),
\end{align*}
and the constraint is
\begin{equation}
    g_{\mathrm{tri}}(x)=\min\{h_{T_1}(x),h_{T_2}(x)\}.
\end{equation}
The reward is a sum of three Gaussian peaks:
\begin{equation}
    r_{\mathrm{tri}}(x)
    =-1+3.8\sum_{j=1}^{3} a_j
    \exp\!\left(-\frac{\|x-m_j\|_2^2}{2s_j^2}\right),
\end{equation}
with
\begin{align*}
    (m_1,m_2,m_3)&=((3.15,0.70),(1.55,0.35),(-2.15,-0.15)),\\
    (s_1,s_2,s_3)&=(0.34,0.55,0.70),\\
    (a_1,a_2,a_3)&=(1.90,0.55,0.40).
\end{align*}
The strongest peak lies just outside $T_2$, making concentration near this peak rewarding but frequently infeasible.

\paragraph{Striped Tunnel.}
Let $T$ have vertices $(-1.5,-2.6)$, $(-1.5,2.6)$, and $(5.2,0)$. The feasible region is its intersection with the band $|x_2|\leq1.15$, excluding the interiors of three circular regions. We use
\begin{equation}
    g_{\mathrm{str}}(x)
    =\max\!\left\{
        h_T(x),\ |x_2|-1.15,\quad
        \max_{j=1,2,3}\bigl(\rho_j^2-\|x-o_j\|_2^2\bigr)
    \right\},
\end{equation}
where
\begin{align*}
    (o_1,o_2,o_3)&=((2.4,0.55),(3.45,-0.55),(4.45,0.15)),\\
    (\rho_1,\rho_2,\rho_3)&=(0.72,0.72,0.68).
\end{align*}
The reward consists of vertical stripes with increasing amplitudes:
\begin{equation}
\begin{split}
    r_{\mathrm{str}}(x)
    ={}&-0.5+1.8\exp\!\left(-\frac{x_2^2}{2(0.95)^2}\right)
    \sum_{j=1}^{4} a_j
    \exp\!\left(-\frac{(x_1-b_j)^2}{2s_j^2}\right)\\
    &+0.8\exp\!\left(-\frac{x_2^2}{2(0.80)^2}\right),
\end{split}
\end{equation}
where $(b_1,b_2,b_3,b_4)=(2.2,3.1,4.0,4.9)$,
$(s_1,s_2,s_3,s_4)=(0.22,0.22,0.24,0.24)$, and
$(a_1,a_2,a_3,a_4)=(0.70,1.00,1.25,1.55)$.
The circular exclusions overlap the rewarding part of the corridor.

\paragraph{Computing the optimized distributions.}
Without a constraint, the solution is
$q_0(x)\propto p_{\mathrm{pre}}(x)\exp(r(x)/\alpha)$.
The CFO solution has the form
\begin{equation}
    q_{\mathrm{CFO},c}(x)
    \propto p_{\mathrm{pre}}(x)
    \exp\!\left(\frac{r(x)-\nu_c g(x)}{\alpha}\right).
    \label{eq:2d-cfo}
\end{equation}
If $\mathbb{E}_{q_0}[g(X)]\leq c$, we set $\nu_c=0$.
Otherwise, we bracket a feasible multiplier by repeated doubling from $1$
and perform $80$ bisection iterations to solve
$\mathbb{E}_{q_{\mathrm{CFO},c}}[g(X)]=c$.

For CCFO, let $s_0=q_0(\mathcal{F})$ and $f=1-\beta$.
If $f\leq s_0$, the constraint is inactive and the solution is $q_0$.
If $f>s_0$, the solution is
\begin{equation}
    q_{\mathrm{CCFO},\beta}(x)=
    \begin{cases}
        \dfrac{f}{s_0}q_0(x), & x\in\mathcal{F},\\[4pt]
        \dfrac{1-f}{1-s_0}q_0(x), & x\notin\mathcal{F}.
    \end{cases}
    \label{eq:2d-ccfo}
\end{equation}
In particular, $\beta=0$ gives $q_0$ conditioned on $\mathcal{F}$.
These solutions are computed to numerical precision on the discrete grid; they do not require stochastic training.

\paragraph{Evaluation and visualization.}
We compute expected reward, feasibility probability, and expected constraint value by summing over the entire grid. For each visual panel, we draw $700$ samples with random seed $0$. Independent Gaussian jitter with standard deviation $0.24\times0.0625=0.015$ per coordinate is added for display, and marker types are determined by evaluating $g$ at the displayed positions.
This display jitter can move a point across a nearby boundary; the reported metrics refer to the original grid distributions. The visualizations show $[-4,4]\times[-3,3]$, whereas all numerical results use the full grid domain.

\subsubsection{Additional results}

\begin{figure}
    \centering
    \includegraphics[width=1.0\linewidth]{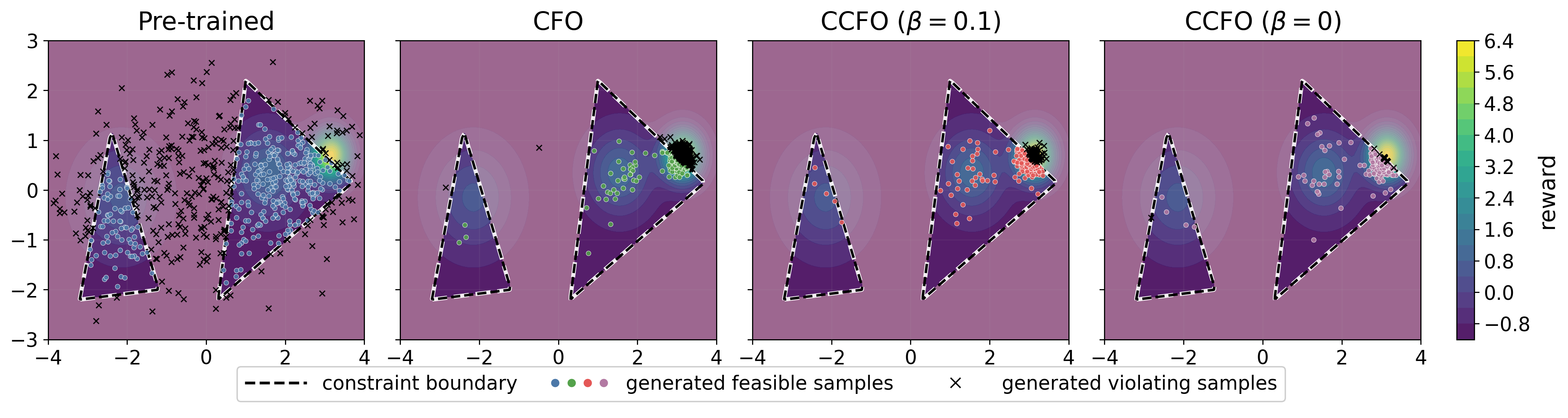}
    \caption{Generated samples in the supplementary \textbf{Triangles} example. Background colors indicate reward, with a translucent pink overlay outside the feasible set. Dashed curves mark the constraint boundary; colored circles denote feasible samples and black crosses denote violations. CFO satisfies its expected constraint while assigning substantial mass outside the two triangles. CCFO controls feasibility through the violation budget $\beta$.}
    \label{fig:2d-triangles}
\end{figure}

\paragraph{An additional example: Triangles.}
Figure~\ref{fig:2d-triangles} considers a disconnected feasible set formed by the union of two triangles, with the strongest reward peak located just outside the right triangle. CFO with $c=0$ satisfies its expected constraint at equality, yet only $37.3\%$ of its probability mass is feasible.
In contrast, CCFO attains $90\%$ feasibility with $\beta=0.1$ and restricts its support to the feasible set with $\beta=0$. Allowing a $10\%$ violation budget increases expected reward from $4.573$ to $4.675$. This additional example illustrates that direct control of feasibility also applies when the feasible region has multiple disconnected components.

\paragraph{Quantitative comparison.}
Table~\ref{tab:2d-metrics} reports the distribution-level metrics for both examples. In Striped Tunnel, the unconstrained reward-tilted distribution already has $\mathbb{E}[g(X)]\approx-3.80\times10^{-4}$, so CFO with $c=0$ leaves it unchanged despite a $61.7\%$ violation probability. These examples demonstrate that an expected constraint on a signed function does not directly specify the probability of satisfying that constraint.CCFO attains the prescribed $90\%$ feasibility in both examples. In Stripe Tunnel, allowing a $10\%$ violation budget improves expected reward from $0.658$ to $0.733$ relative to $\beta=0$, consistent with the behavior in Triangles.

\begin{table}[t]
    \centering
    \small
    \caption{Metrics computed over the full grid. Unconstrained FT denotes
    the reward-tilted distribution $q_0$. CFO uses $c=0$.}
    \label{tab:2d-metrics}
    \begin{tabular}{llrrr}
        \toprule
        Example & Method & $\mathbb{E}[r(X)]$
        & $\Pr(g(X)\leq0)$ & $\mathbb{E}[g(X)]$ \\
        \midrule
        Triangles & Pre-trained
        & $-0.215$ & $0.550$ & $0.00156$ \\
        & Unconstrained FT
        & $5.327$ & $0.262$ & $0.06652$ \\
        & CFO
        & $5.041$ & $0.373$ & $0.00000$ \\
        & CCFO ($\beta=0.1$)
        & $4.675$ & $0.900$ & $-0.08499$ \\
        & CCFO ($\beta=0$)
        & $4.573$ & $1.000$ & $-0.10875$ \\
        \midrule
        Striped Tunnel & Pre-trained
        & $0.426$ & $0.587$ & $-0.16646$ \\
        & Unconstrained FT
        & $1.120$ & $0.383$ & $-0.00038$ \\
        & CFO
        & $1.120$ & $0.383$ & $-0.00038$ \\
        & CCFO ($\beta=0.1$)
        & $0.733$ & $0.900$ & $-0.35925$ \\
        & CCFO ($\beta=0$)
        & $0.658$ & $1.000$ & $-0.42863$ \\
        \bottomrule
    \end{tabular}
\end{table}

\paragraph{Reward--feasibility trade-offs.} We keep the reference distribution, reward, constraint function, grid, and $\alpha$ fixed, and vary only the constraint threshold. For CFO, we sweep $201$ equally spaced expected-constraint thresholds from $\mathbb{E}_{q_0}[g(X)]$ down to the threshold attaining $99.9\%$ feasibility. The resulting threshold intervals are approximately $[-0.962827,0.066518]$ for Triangles and $[-1.001064,-0.000380]$ for Striped Tunnel.
For CCFO, we sweep $201$ equally spaced feasibility targets from $s_0$ to $1$, equivalently varying $\beta$ from $1-s_0$ to $0$. Each curve is plotted against its \emph{achieved} feasibility probability, and the vertical axis reports expected reward without subtracting the KL penalty. We additionally solve for CFO thresholds attaining exactly $90\%$ feasibility; these are approximately $-0.696564$ and $-0.690502$, respectively.

\begin{figure}[H]
    \centering
    \includegraphics[width=0.5\linewidth]{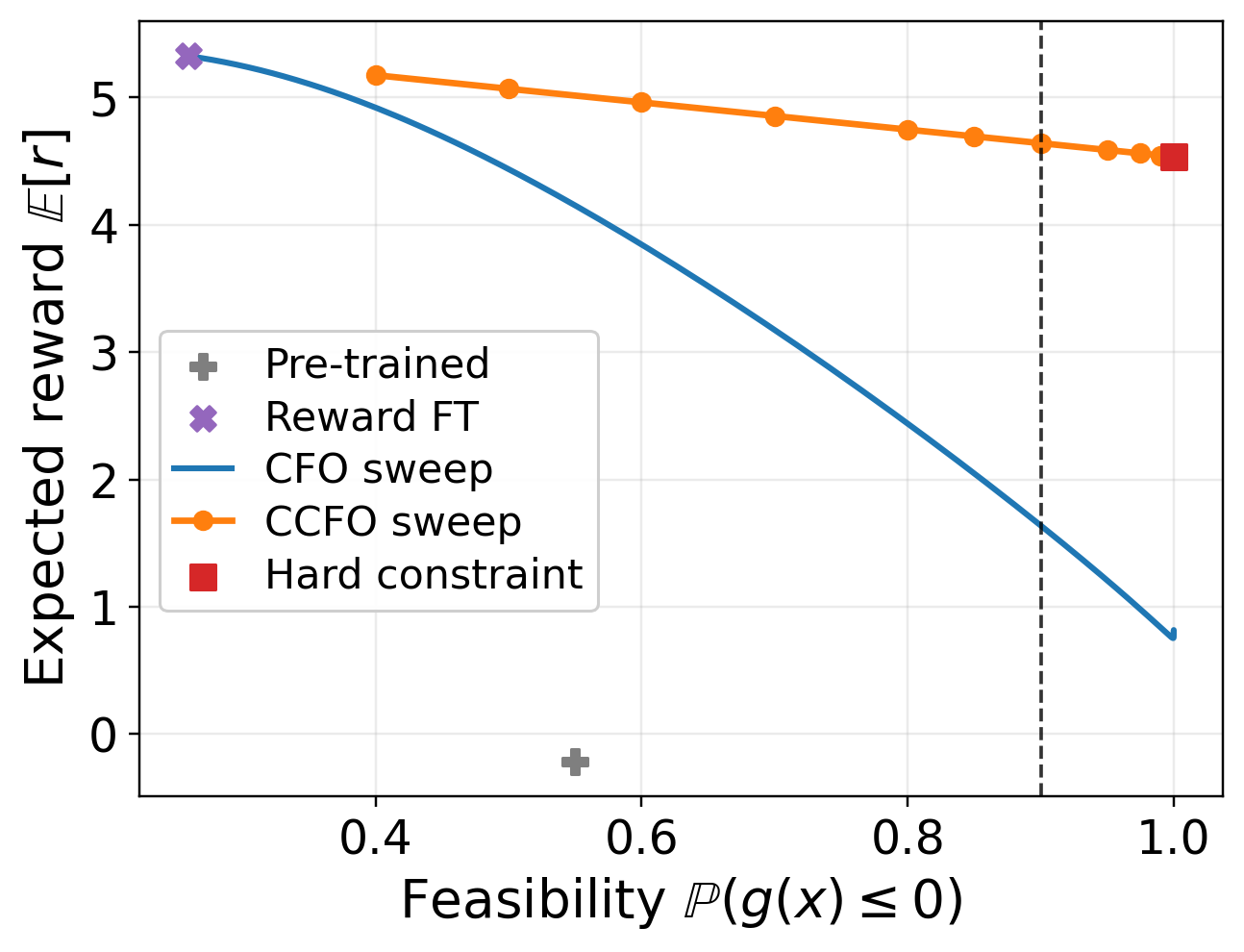}
    \caption{Reward--feasibility trade-offs in the ``triangle'' example.}
    \label{fig:2D_pareto_triangle}
\end{figure}

Figure~\ref{fig:2D_pareto_triangle} shows that CCFO achieves a higher expected reward at matched feasibility throughout the evaluated CFO sweep, except at the shared unconstrained endpoint where the two methods coincide. At $90\%$ feasibility, the rewards are $4.675$ versus $1.645$ in Triangles and $0.733$ versus $0.480$ in Striped Tunnel.
Thus, CCFO improves the empirical reward--feasibility frontier over th CFO family in these examples.



\clearpage
\newpage

\subsection{Text-to-image generation}
\label{app:text_to_image}

\subsubsection{Implementation details}
\label{app:text_to_image_implementation}

\paragraph{Experimental setup.}
We study constrained text-to-image generation, where the objective is to improve text-rendering accuracy while maintaining visual aesthetics. We use Stable Diffusion 3.5 Medium as the pretrained model and build our fine-tuning pipeline on DiffusionNFT~\citep{zheng2025diffusionnft}.
We use the OCR prompt dataset provided with its implementation. After removing duplicate training prompts and train--test overlap, the dataset contains 19,648 training prompts and 1,018 held-out test prompts. 

\paragraph{Reward and constraint.}
The reward $r(x,c)\in[0,1]$ measures how accurately image $x$ renders
the target text specified in prompt $c$. We use the English PaddleOCR
recognizer and follow the OCR scoring convention of the underlying
implementation. The target is the first double-quoted text span in
the prompt. Both the target and recognized text are lowercased and
have spaces removed. The reward is one if the recognized text
contains the target; otherwise, it is one minus the Levenshtein
distance normalized by the target length, clipped to $[0,1]$.
Thus, the reward provides partial credit rather than measuring
binary exact-match accuracy.

Let $a(x)$ denote the aesthetic score, computed using the frozen
CLIP ViT-L/14-based aesthetic predictor. We define
\[
    g(x)=\tau-a(x),
    \qquad
    h(x)=\mathbf{1}\{a(x)\geq\tau\},
    \qquad
    \tau=5.3.
\]
The threshold is selected using pretrained samples from training
prompts only: we round the median aesthetic score of the calibration
pool to one decimal place. The chance constraint is
$\mathbb{E}[h(x)]\geq 1-\beta$, where the expectation includes both
the prompt distribution and conditional image generation.

\paragraph{Fine-tuning protocol.}
All fine-tuning methods use DiffusionNFT as the backbone. Each run uses two NVIDIA GH200 GPUs and 50 optimizer updates.
Each update collects 1,152 images, comprising 48 prompt groups with 24 images per group. The per-GPU microbatch size is 12, with 48 gradient-accumulation steps and one inner training epoch per rollout. Training uses $512\times512$ images, the deterministic DPM2 sampler with 10 sampling steps, and classifier-free guidance (CFG) scale 1.0.
We use AdamW with a constant learning rate of $10^{-4}$, $(\beta_1,\beta_2)=(0.9,0.999)$, weight decay $10^{-4}$, $\epsilon=10^{-8}$, and gradient-norm clipping at 1.0.
We set the reference-regularization coefficient to $\kappa=10^{-2}$. Specifically, this coefficient weights the mean-squared discrepancy between the trainable and frozen pretrained velocity predictions.
We evaluate exponential-moving-average adapter weights, with EMA decay capped at 0.9.
All fine-tuning methods use the same pre-trained model, the same solver, and the same computational budget.

\paragraph{Constraint handling and calibration.}
CFO and CCFO use the respective modified rewards
\[
    R_{\mathrm{CFO}}(x,c)
      =r(x,c)+\lambda\bigl(a(x)-\tau\bigr),
    \qquad
    R_{\mathrm{CCFO}}(x,c)
      =r(x,c)+\lambda_\beta h(x).
\]
For CCFO, we compute $\lambda_\beta$ before fine-tuning using a
fixed pool of 64 training prompts and 16 pretrained samples per
prompt. 
The main quantitative table reports CCFO with $\beta=0.18$
and CFO with $\lambda=0.20$. The former corresponds to the
calibrated multiplier $\lambda_\beta\approx0.46067$.

\paragraph{Additional baselines.}
Pre-trained denotes the unmodified pre-trained model. Reward FT optimizes
the OCR reward without any constraint, whereas Gated reward FT uses
$R(x,c)=r(x,c)\mathbf{1}\{a(x)\geq 5.3\}$.
We also implement CGM \citep{smith2025calibrating}, a framework of calibrating generative models to distributional equality constraints. Note that the original CGM methods, including CGM-reward and CGM-relax, do not incorporate reward maximization. Nevertheless, we implement the reward-augmented adaptations of both approaches, targeting the equality $\mathbb{E}[h(x)]=0.90$.
Specifically, CGM-reward uses an offline-calibrated indicator bonus with multiplier approximately 0.70142, while
CGM-relax uses the squared moment penalty $50(\mathbb{E}[h(x)]-0.90)^2$, in addition to OCR reward maximization. 

\paragraph{Evaluation.}
For the main quantitative table, each method
is evaluated on all 1,018 held-out prompts, generating one image
per prompt in each of four sampling rounds. Sampling seeds are
paired across methods, using seed bases 2,700,000, 2,800,000,
and 2,900,000, plus the prompt index.
Evaluation uses the same resolution, sampler, sampling-step count,
and CFG scale as training.

We report mean OCR reward over all samples, feasibility,
mean OCR reward conditional on feasibility, ImageReward,
HPS v2.1, and CLIPScore. All metrics are computed from the same
generated images. OCR is always evaluated using the original,
unmodified reward, including for Gated reward FT.
Conditional OCR is computed on each method's own feasible subset.
For each metric, we report the mean and standard deviation over 3 seeds.

\subsubsection{Additional results}

\paragraph{Ablation on different $\beta$.} 
Table~\ref{tab:image_results_full} shows how $\beta$ affects the
empirical reward--feasibility trade-off. We observe that most CCFO settings achieve the desired target feasibility, i.e., feasibility is larger than $1-\beta$. Reducing $\beta$ from $0.30$ to $0.07$ increases aesthetic feasibility from $83.79\%$ to $98.23\%$, while decreasing mean OCR from $0.8984$ to $0.3473$.
An intermediate choice, $\beta=0.18$, achieves an OCR score of $0.7891$ with $90.67\%$ feasibility, together with the highest ImageReward and HPS among the reported CCFO settings.
Thus, small values of $\beta$ favor constraint satisfaction, but can reduce text-rendering performance.

\begin{table}[H]
\caption{Comprehensive comparison on text-to-image generation. CFO and CCFO are evaluated with different values of $\lambda$ and $\beta$, respectively. }
\label{tab:image_results_full}
\centering
\resizebox{\textwidth}{!}{
\begin{tabular}{lcccccc}
\toprule
Method
& \shortstack{Mean OCR $\uparrow$\\{\small (all)}}
& \shortstack{Feasibility (\%) $\uparrow$\\
  {\small $\mathbb{P}(\text{aesthetic}\geq 5.3)$}}
& \shortstack{Mean OCR $\uparrow$\\{\small (given feasible)}}
& ImageReward $\uparrow$
& HPS $\uparrow$
& ClipScore $\uparrow$ \\
\midrule
Pre-trained
& 0.1140 & 54.03 & 0.0905 & -0.3422 & 0.2032 & 0.2646 \\
Reward FT
& 0.9528 & 0.39 & 0.9818 & -1.5696 & 0.1532 & 0.2713 \\
Gated Reward FT
& 0.6174 & 93.20 & 0.6214 & 0.2934 & 0.2385 & 0.2818 \\
Augmented CGM-relax
& 0.5676 & 81.75 & 0.5168 & 0.2932 & 0.2427 & 0.2776 \\
\midrule
CFO ($\lambda=0.02$)
& 0.9427 & 11.20 & 0.9629 & -0.8581 & 0.1848 & 0.2795 \\
CFO ($\lambda=0.12$)
& 0.8804 & 74.46 & 0.8972 & 0.1133 & 0.2351 & 0.2831 \\
CFO ($\lambda=0.17$)
& 0.8479 & 83.30 & 0.8606 & 0.2468 & 0.2389 & 0.2851 \\
CFO ($\lambda=0.20$)
& 0.7817 & 89.26 & 0.7897 & 0.4178 & 0.2417 & 0.2846 \\
CFO ($\lambda=0.35$)
& 0.2446 & 99.71 & 0.2445 & -0.3088 & 0.2185 & 0.2214 \\
\midrule
CCFO ($\beta=0.07$)
& 0.3473 & 98.23 & 0.3467 & 0.1992 & 0.2356 & 0.2569 \\
CCFO ($\beta=0.15$)
& 0.6129 & 93.91 & 0.6144 & 0.1657 & 0.2270 & 0.2670 \\
CCFO ($\beta=0.18$)
& 0.7891 & 90.67 & 0.7947 & 0.4306 & 0.2437 & 0.2780 \\
CCFO ($\beta=0.25$)
& 0.8379 & 88.02 & 0.8535 & 0.2209 & 0.2354 & 0.2776 \\
CCFO ($\beta=0.30$)
& 0.8984 & 83.79 & 0.9081 & 0.0093 & 0.2264 & 0.2785 \\
CCFO ($\beta=0.42$)
& 0.9066 & 52.16 & 0.9171 & -0.2136 & 0.2139 & 0.2831 \\
\bottomrule
\end{tabular}
}
\end{table}

\begin{figure}[H]
    \centering
    \includegraphics[width=1.0\linewidth]{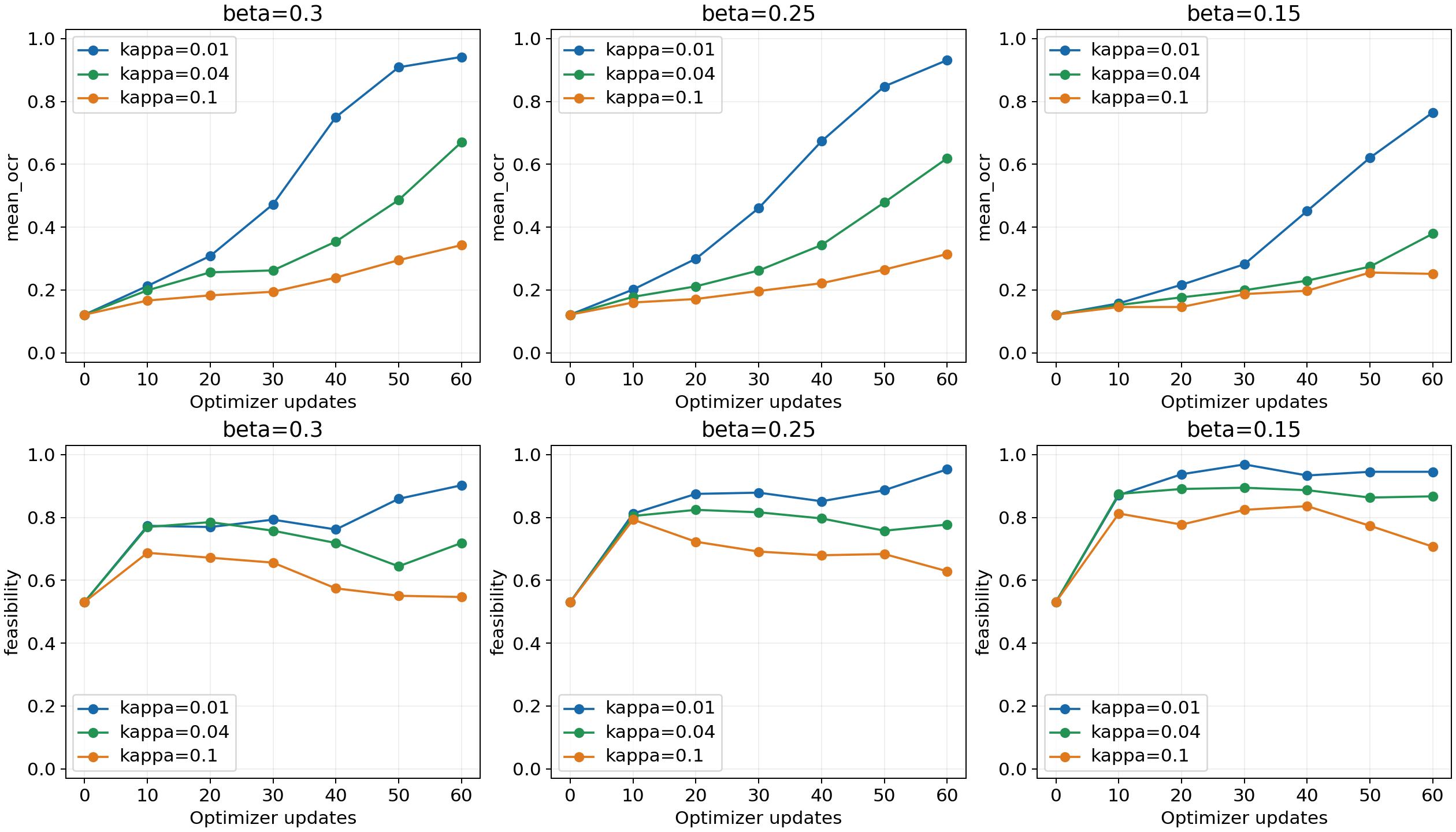}
    \caption{Training trajectories under different regularization
        coefficients $\kappa$. The top and bottom rows show mean OCR and aesthetic feasibility,
        respectively. Columns correspond to
        $\beta=0.30$, $0.25$, and $0.15$.}
    \label{fig:ablation_image_checkpoint_trajectories}
\end{figure}

\paragraph{Ablation on different regularization coefficient $\kappa$.} We compare the reference-regularization coefficients
$\kappa\in\{0.01,0.04,0.1\}$ at
$\beta\in\{0.15,0.25,0.30\}$. For this ablation, we evaluate checkpoints every ten optimizer updates up to $60$ updates. 
Fig.~\ref{fig:ablation_image_checkpoint_trajectories} shows their evolution during training. We observe that the OCR increases in all the settings. Larger values of $\kappa$ lead to slower reward improvement. Large $\kappa$ (0.1) slows OCR improvement without yielding higher final feasibility. 
In both $\kappa=0.01,0.04$ settings, the performance is more stable, and the target feasibility is first achieved at around 10 optimizer updates.

\begin{figure}[H]
    \centering
    \includegraphics[width=1.0\linewidth]{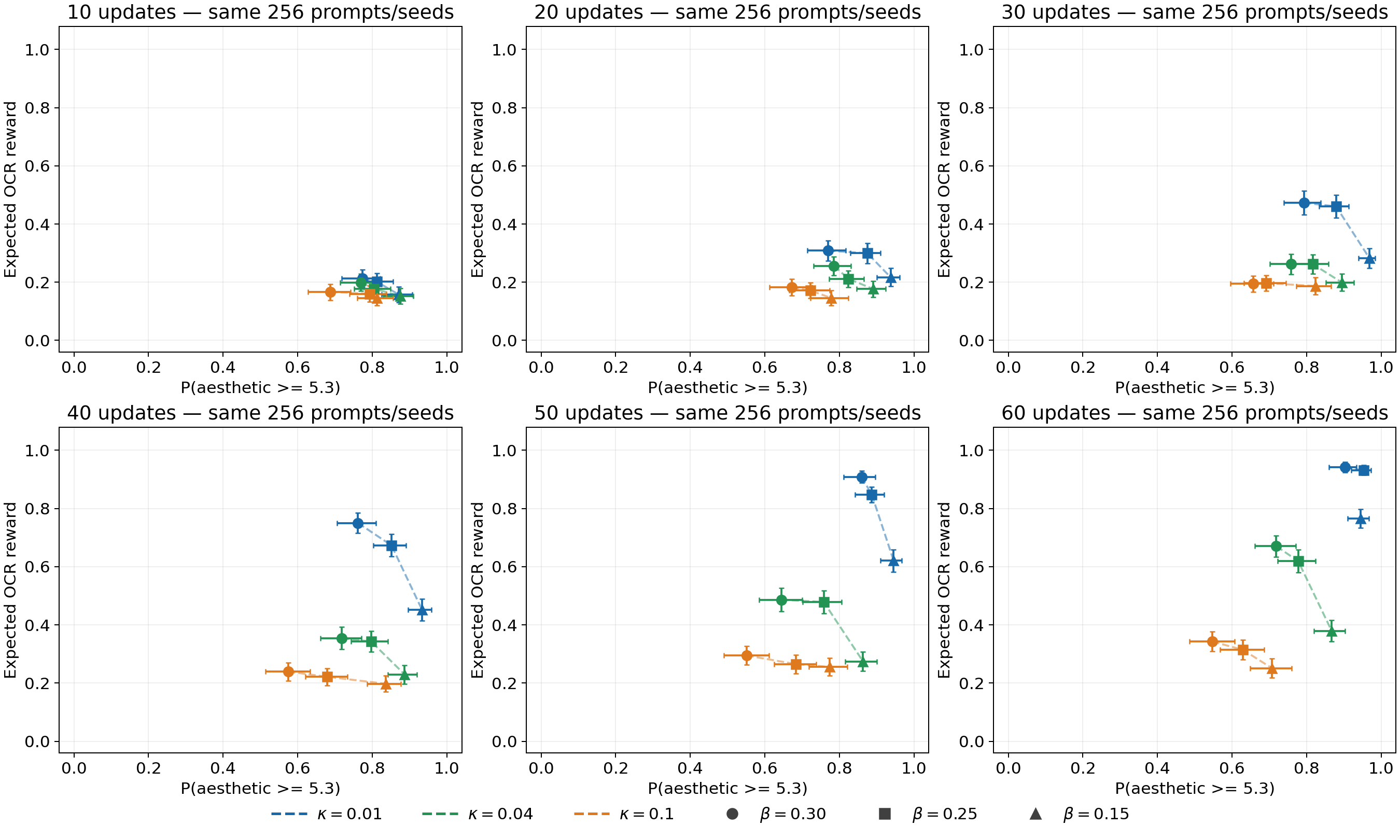}
    \caption{Reward--feasibility trade-offs across training checkpoints
        for different $\beta$ and $\kappa$.}
    \label{fig:ablation_pareto_by_checkpoint}
\end{figure}

Fig.~\ref{fig:ablation_pareto_by_checkpoint} compares the resulting reward--feasibility trade-offs. We observe again that large values of $\beta$ lead to large OCR scores and small feasibility in all three settings, and the setting of $\kappa=0.01$ achieves the best trade-offs.

\clearpage
\newpage

\subsection{Protein design}
\label{sec:protein_design}

\subsubsection{Implementation details}
\label{sec:protein_implementation}

\paragraph{Experimental setup.}
We study constrained protein sequence optimization on the TrpB
benchmark using the pretrained model and fitness oracle released
with SGPO~\citep{yang2026steering}.
The generative backbone is the Continuous-ESM diffusion model,
which operates in a continuous embedding space and generates
sequences of length 389.
Fitness and mutation distance are evaluated on the 15 designated
residue positions
$\mathcal{S}=\{117,118,119,162,166,182,183,184,185,186,
227,228,230,231,301\}$, using one-based indexing.
The reward $f(x)$ is the predicted fitness from the released
ensemble of 20 multilayer perceptrons applied to one-hot encodings
of these residues. We average the nonnegative predictions of the
ensemble members and disable the additional Hamming-distance
penalty. All reported fitness values are oracle predictions,
rather than experimental measurements. For the main results, we use the KL regularization $\alpha=0.5$.

Let $x^{\mathrm{WT}}$ denote the reference sequence of the wild-type protein and define
\begin{equation}
d(x,x^{\mathrm{WT}})
=
\sum_{j\in\mathcal{S}}
\mathbf{1}\{x_j\neq x_j^{\mathrm{WT}}\}.
\end{equation}
We consider the feasibility event
$F(x)=\{d(x,x^{\mathrm{WT}})\geq 8\}$ and seek to maximize
expected fitness subject to
$\mathbb{P}_{p_\theta}(F)\geq q$.
Oracle-invalid outputs are assigned zero reward and treated as
infeasible. The constraint encourages sequence-level departure
from the wild-type protein at the designated sites.

\paragraph{Reward-weighted fine-tuning.}
We implement fine-tuning through reward-weighted endpoint
denoising as in \citep{lee2023aligning}. A shared offline reference pool contains 2,048 samples
from the pretrained generator, with an additional 512 independent
reference samples used for support diagnostics.
For a method-specific utility $R$, we construct globally
normalized weights
\begin{equation}
w_i(R)
=
\frac{\exp(R(x_i)/\alpha)}
{\sum_{j=1}^{N}\exp(R(x_j)/\alpha)},
\qquad N=2,048.
\label{eq:protein_weights}
\end{equation}
These weights approximate the exponential tilt
$p_R(x)\propto p^{\mathrm{pre}}(x)\exp(R(x)/\alpha)$.

At each optimization step, we sample reference endpoints with
replacement according to these weights. Given an endpoint $z_i$,
we draw $t\sim\mathcal{U}(0,1)$ and
$\xi\sim\mathcal{N}(0,I)$, construct
\begin{equation}
z_t
=
\sin\left(\frac{\pi t}{2}\right)z_i
+
\cos\left(\frac{\pi t}{2}\right)\xi,
\end{equation}
and train the endpoint predictor $D_\theta(z_t,t)$ to reconstruct
$z_i$ using a mean-squared error loss.
Consequently, neither the fitness oracle nor the discrete
constraint needs to be differentiable.

\paragraph{Methods and constraint calibration.}
Gated reward fine-tuning and CFO use
\begin{equation}
R_{\mathrm{gated}}(x)=f(x)\mathbf{1}_{F}(x),
\qquad
R_{\mathrm{CFO}}(x)=f(x)+\mu\bigl(d(x,x^{\mathrm{WT}})-8\bigr),
\end{equation}
respectively. Their target weights remain fixed throughout
training. For CFO, we sweep
$\mu\in\{0.189108,0.241837,0.306832,0.404155\}$.
These coefficients are calibrated on the reference pool to
cover a range of ideal feasibility levels.

The hard-constraint CCFO utility is
$R_{\mathrm{CCFO}}(x)=f(x)+\lambda\mathbf{1}_{F}(x)$.
We initialize $\lambda$ using the estimated optimal multiplier. To compensate for imperfect distribution fitting, we subsequently update it using separate batches of
256 generated samples every 40 optimization steps:
\begin{equation}
\lambda_{k+1}
=
\Pi_{[0,4]}
\left[
\lambda_k+
\operatorname{clip}
\left(\eta_k(q-\widehat{p}_k),-0.4,0.4\right)
\right],
\label{eq:protein_controller}
\end{equation}
where $\widehat{p}_k$ is the estimated hard feasibility.

For the higher-target CCFO settings, we additionally use the
constraint-shaping feature
\begin{equation}
h_{\epsilon,\tau}(x)
=
(1-\epsilon)\mathbf{1}_{F}(x)
+
\epsilon\,
\sigma\left(
\frac{d(x,x^{\mathrm{WT}})-7.5}{\tau}
\right),
\end{equation}
with both terms set to zero for oracle-invalid outputs, and
replace the training utility by $f(x)+\lambda h_{\epsilon,\tau}(x)$.
Feedback and evaluation always use the original hard event.
This is a practical skill used to handle the sparse training signal induced by the indicator function.

The core CCFO sweep uses $q\in\{0.6,0.7,0.8,0.9\}$.
We set $\epsilon=1.25(q-0.5)$.

\paragraph{Training details.}
All models are initialized from the same original pretrained
checkpoint and trained for 1,000 AdamW updates with learning
rate $5\times10^{-6}$, zero weight decay, and gradient-norm
clipping at 1.
Generation uses 50 ancestral denoising steps with a cosine
schedule, followed by the full frozen pretrained terminal
decoder and deterministic tokenwise argmax decoding.
Training is performed on a single NVIDIA RTX 5090 GPU, and the
final checkpoint is used for evaluation.

\paragraph{Evaluation metrics.}
The core Pareto comparison aggregates final-checkpoint results
over three training seeds per setting and reports the mean and
sample standard deviation across seeds.
Its horizontal axis is the realized feasibility, and its
vertical axis is mean raw fitness over all generated samples.
For detailed evaluation of representative checkpoints, we
generate 4,096 fresh samples per model. We report
$\mathbb{E}[f(X)]$,
$\mathbb{P}(F)$,
$\mathbb{E}[f(X)\mid F]$,
and $\mathbb{P}(F,f(X)>c)$.
Diversity is measured by the average sitewise Shannon entropy
over the 15 designated positions:
\begin{equation}
H(\mathcal{D})
=
-\frac{1}{15}
\sum_{j\in\mathcal{S}}
\sum_{a\in\mathcal{A}}
\widehat{p}_j(a)\log_2\widehat{p}_j(a),
\end{equation}
where $\mathcal{A}$ is the canonical amino-acid alphabet.
We also report the number of distinct canonical 15-residue
designs satisfying both feasibility and $f(x)>1$.

\subsubsection{Additional results}

\paragraph{Ablation on different $q=1-\beta$.}
Table~\ref{tab:trpb_selected_comparison} reports the performance of CCFO under different target feasibility levels $q$.
CCFO consistently achieves the desired feasibility across $q\in\{0.6,0.7,0.8,0.9\}$.
As $q$ increases, the optimization places greater emphasis on constraint satisfaction, leading to a gradual decrease in overall mean fitness.
Interestingly, the mean fitness among feasible samples remains relatively stable for $q=0.6,0.7,0.8$, but decreases at $q=0.9$, suggesting that enforcing an excessively high feasibility level can compromise the quality of feasible designs.
Despite this decrease, CCFO still achieves higher fitness than CFO at a comparable feasibility level.
Moreover, CCFO produces more distinct designs that are both feasible and high-fitness.

\begin{table}[H]
\centering
\caption{Protein design performance with $\alpha=0.5$ on protein sequence generation averaged over 3 seeds.}
\label{tab:trpb_selected_comparison}
\resizebox{\textwidth}{!}{
\begin{tabular}{lcccccc}
\toprule
Method / checkpoint
& \shortstack{Mean fitness\\(all)}
& \shortstack{Feasibility\\(\%)}
& \shortstack{Mean fitness\\(given feasible)}
& \shortstack{Entropy\\(all, bits/site)}
& \shortstack{Entropy\\(given feasible, bits/site)}
& \shortstack{Distinct designs\\$F \cap \{f>1\}$} \\
\midrule
CFO $\mu_1$ 
& 0.407 & 50.69 & 0.342 & 1.645 & 1.778 & 73 \\
CFO $\mu_2$ 
& 0.368 & 63.54 & 0.327 & 1.705 & 1.783 & 85 \\
CFO $\mu_3$ 
& 0.331 & 79.57 & 0.312 & 1.763 & 1.802 & 84 \\
CFO $\mu_4$ 
& 0.266 & 89.50 & 0.259 & 1.848 & 1.866 & 65 \\
\midrule
CCFO $q=0.6$ 
& 0.411 & 66.96 & 0.402 & 1.608 & 1.677 & 129 \\
\addlinespace
CCFO $q=0.7$ 
& 0.406 & 71.48 & 0.399 & 1.592 & 1.653 & 136 \\
CCFO $q=0.8$ 
& 0.392 & 82.30 & 0.384 & 1.657 & 1.703 & 142 \\
CCFO $q=0.9$ 
& 0.301 & 90.01 & 0.297 & 1.717 & 1.741 & 88 \\
\bottomrule
\end{tabular}
}
\end{table}

\paragraph{Ablation on different KL-regularization parameter $\alpha$.} 
Table~\ref{tab:trpb_alpha_ablation} shows how $\alpha$ influences the performance. We observe that CCFO achieves the target feasibility $q=0.7$ across three settings of $\alpha=\{0.2,0.5,1.0 \}$. A small value of $\alpha$ leads to larger fitness values, with, however, the diversity decreased compared to the pre-trained model. This is also common for the KL-regularized fine-tuning problem.
At the intermediate level $\alpha=0.5$, it improves the feasibility and fitness compared to the pre-trained model, while maintaining the diversity at the same level.

\begin{table}[H]
\centering
\caption{Effect of $\alpha$ on CCFO for TrpB design with target feasibility $q=0.7$. Each model is trained for 1,000 steps with seed 0 and evaluated using 4,096 samples.
}
\label{tab:trpb_alpha_ablation}
\resizebox{\textwidth}{!}{
\begin{tabular}{ccccccc}
\toprule
$\alpha$
& \shortstack{Mean fitness\\(all)}
& \shortstack{Feasibility\\(\%)}
& \shortstack{Mean fitness\\(given feasible)}
& \shortstack{Entropy\\(all, bits/site)}
& \shortstack{Entropy\\(given feasible, bits/site)}
& \shortstack{Distinct designs\\$F \cap \{f>1\}$} \\
\midrule
0.2
& $0.843 $
& $75.81 $
& $0.855 $
& $1.154 $
& $1.184 $
& 894 \\
0.5
& $0.425 $
& $70.07 $
& $0.418 $
& $1.631 $
& $1.689 $
& 146 \\
1.0
& $0.299 $
& $77.29 $
& $0.293 $
& $1.710 $
& $1.764 $
& 79 \\
\bottomrule
\end{tabular}
}
\end{table}

\begin{figure}[H]
    \centering
    \includegraphics[width=1.0\linewidth]{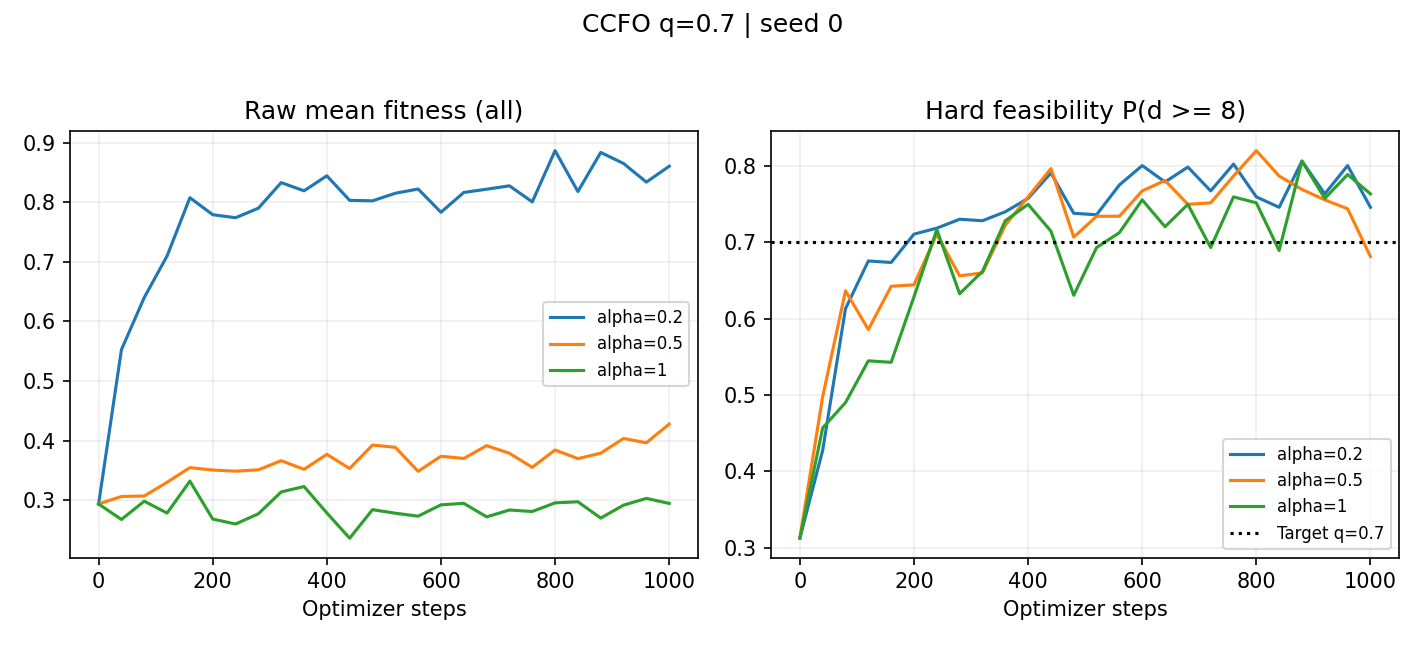}
    \caption{Training curves for different values of $\alpha$ with target feasibility $q=0.7.$}
    \label{fig:ablation:protein_alpha}
\end{figure}

\begin{figure}[H]
    \centering
    \includegraphics[width=1.0\linewidth]{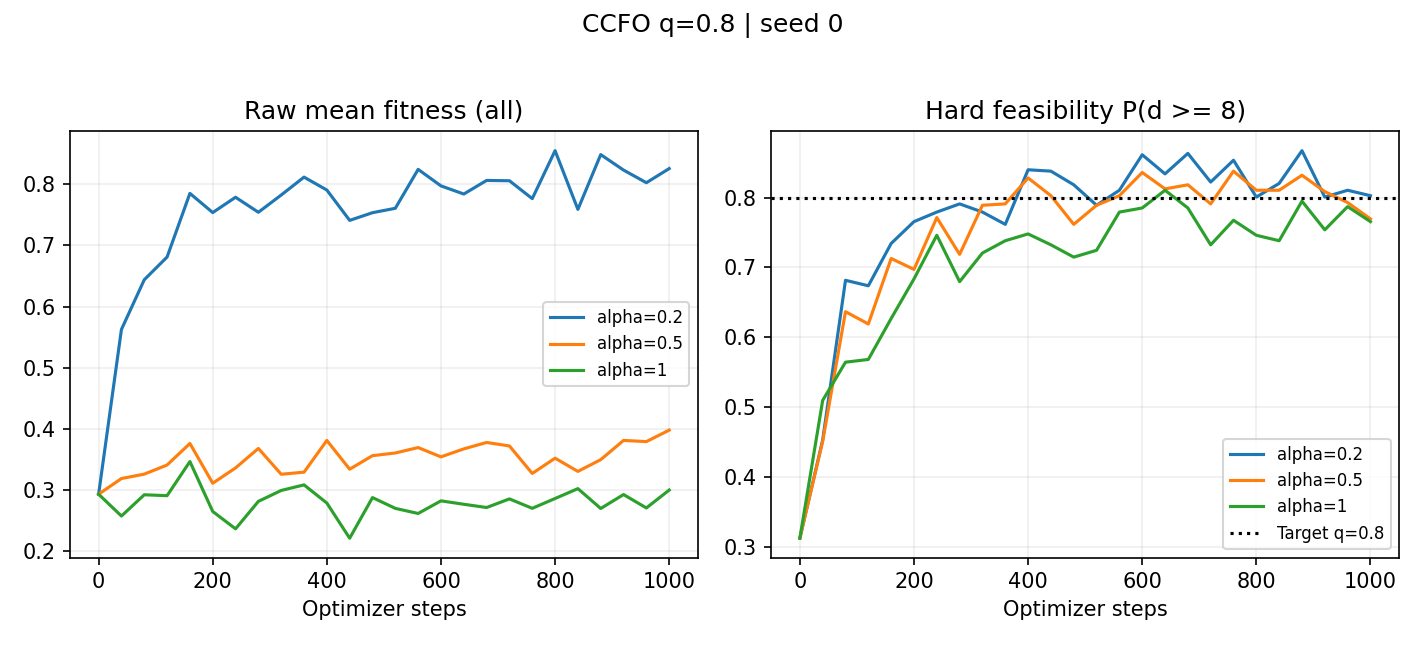}
    \caption{Training curves for different values of $\alpha$ with target feasibility $q=0.8.$}
    \label{fig:ablation:protein_alpha_08}
\end{figure}

Figure~\ref{fig:ablation:protein_alpha} plots the training curves of three settings with the target feasibility $q=0.7$. We observe that feasibility gets to the target $q=0.7$ at around 240 optimizer steps for all settings of $\alpha$, and then oscillate around the target feasibility. For the fitness, the value of $\alpha$ plays a big role. A large value of $\alpha$ can make fitness hardly improved since it enforce a strong penalty of moving far from the pre-trained model. A similar pattern is found for the target feasibility $q=0.8$ in Figure~\ref{fig:ablation:protein_alpha_08}.

\clearpage
\newpage
\section{Text-to-image samples}

\begin{figure}[H]
    \centering
    \includegraphics[width=0.7\linewidth]{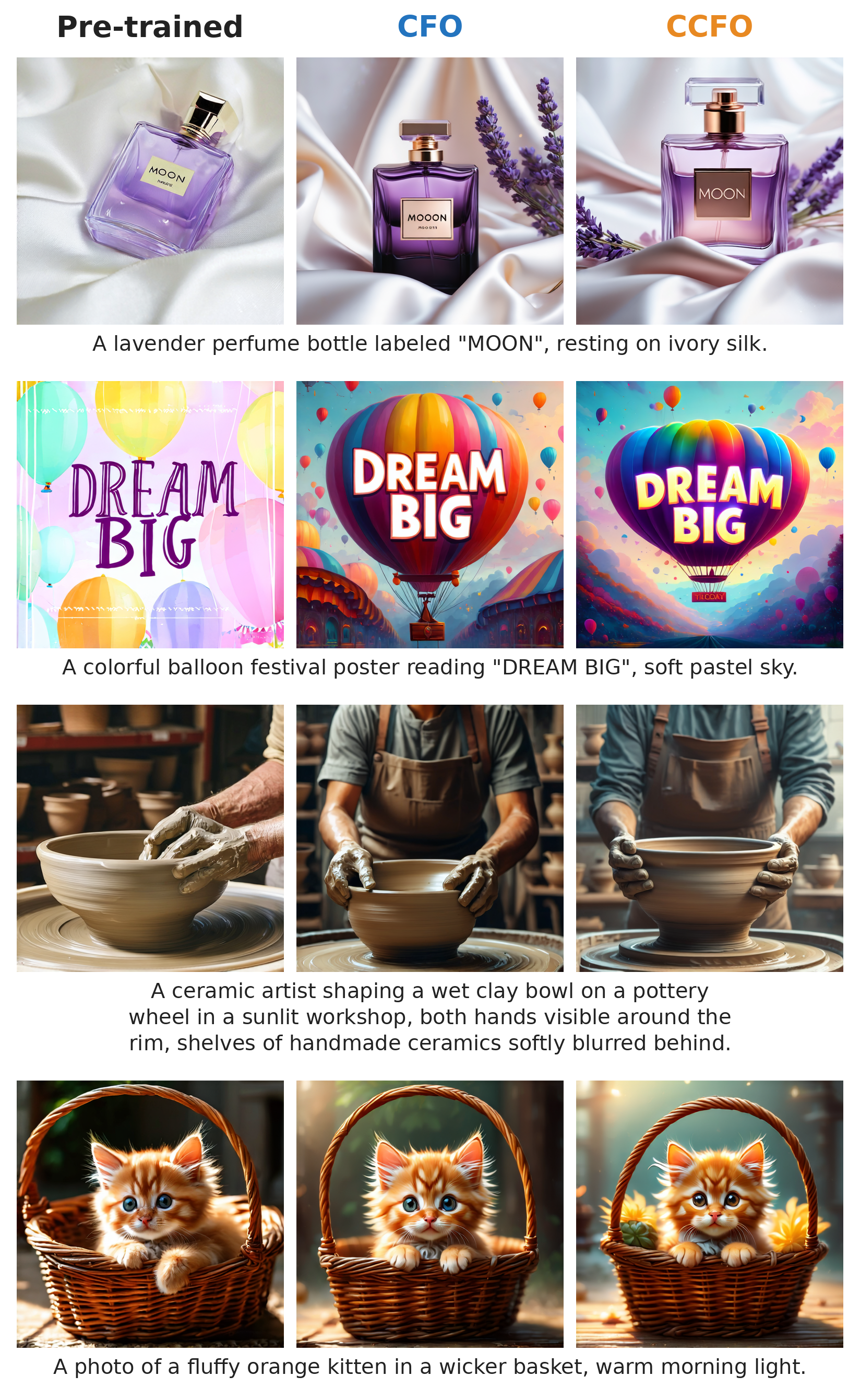}
    \caption{Generated samples by the pre-trained model, CFO and CCFO.}
    \label{fig:app:images}
\end{figure}

\clearpage
\newpage
\section{Visualization of generated protein sequences}

\begin{figure}[H]
    \centering
    \includegraphics[width=1.0\linewidth]{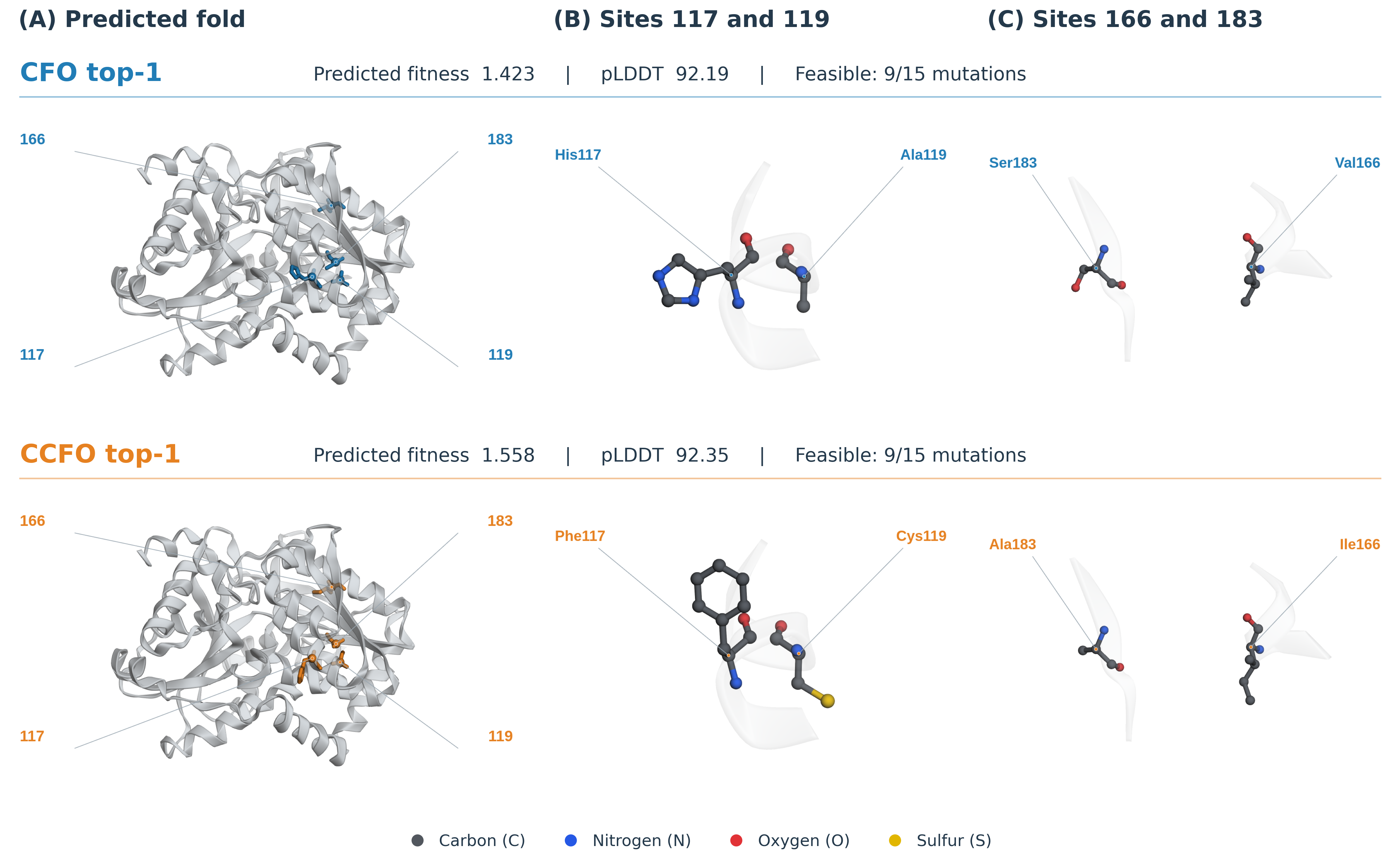}
    \caption{Structural visualization of the highest-fitness feasible TrpB design from CFO and CCFO. (A) Overall predicted folds, highlighting the four positions at which the two designs differ. (B) Detailed views of positions 117 and 119. (C) Detailed views of positions 166 and 183. }
    \label{fig:structure_details}
\end{figure}

\begin{figure}[H]
    \centering
    \includegraphics[width=1.0\linewidth]{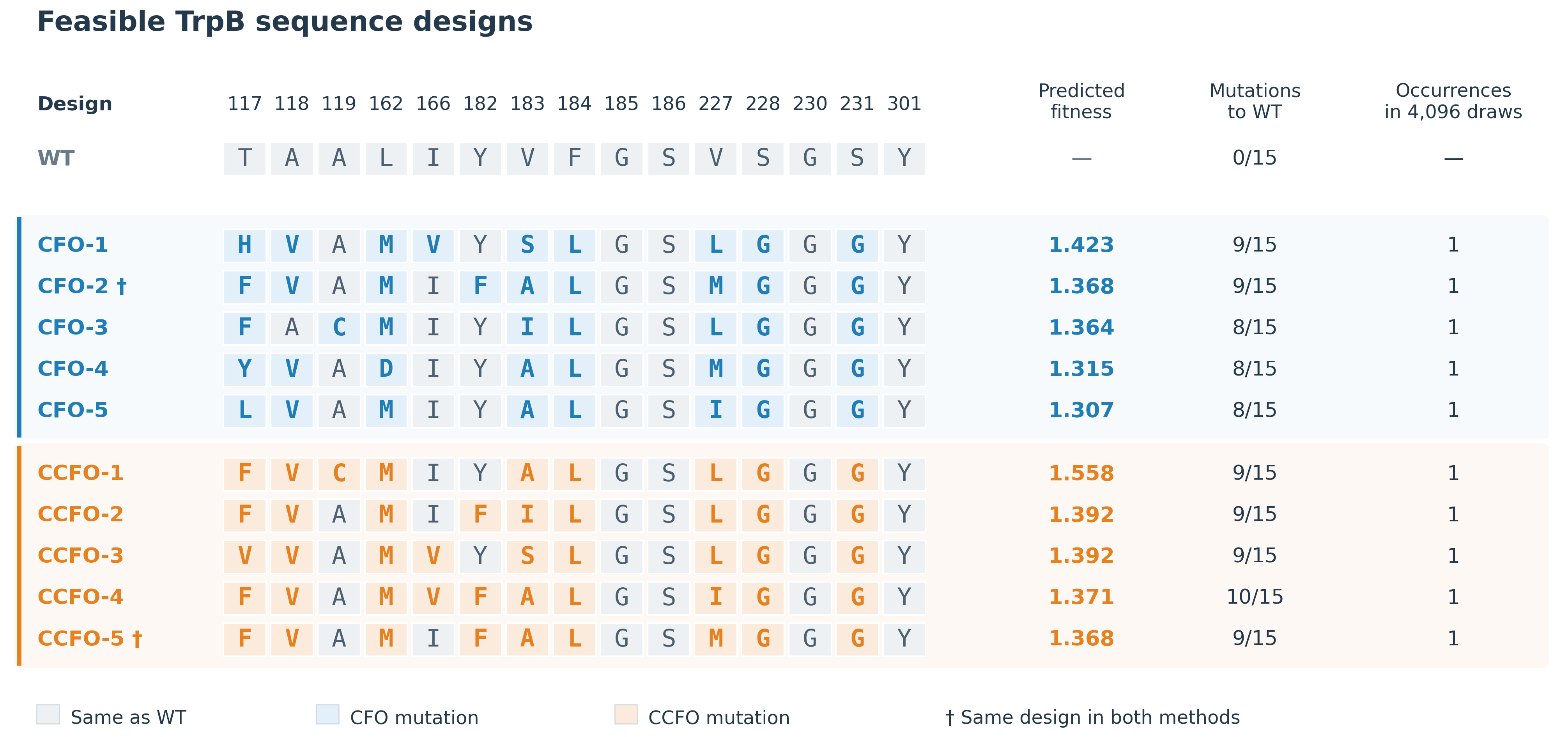}
    \caption{Top-5 feasible TrpB sequence designs generated by CFO and CCFO. Blue and orange cells indicate substitutions relative to WT for CFO and CCFO, respectively; gray cells indicate unchanged residues. The right columns report oracle-predicted fitness, mutation count, and the number of occurrences in the corresponding sample set. A dagger ($\dagger$) marks a design shared by both methods.
}
    \label{fig:protein:top5}
\end{figure}





